\documentclass[10pt,twocolumn,letterpaper]{article}

\usepackage[T1]{fontenc}
\usepackage[pagenumbers]{cvpr} 

\usepackage{cuted} 

\usepackage{currfile} 

\usepackage{caption} 

\usepackage{times}
\usepackage{graphicx}
\usepackage{amsmath,amssymb,mathtools}
\usepackage{booktabs}
\usepackage{multirow}
\usepackage{makecell}
\usepackage{colortbl}
\usepackage{microtype}
\usepackage{xcolor}
\usepackage{enumitem}
\usepackage{url}
\usepackage{algorithm}
\usepackage{algpseudocode}
\usepackage{float}
\usepackage[pagebackref,breaklinks,colorlinks]{hyperref}

\newcommand{\ours}{\textsc{VP-OBS}\xspace}
\newcommand{\joint}{\textsc{Joint}\xspace}
\newcommand{\resident}{\textsc{Compiled VP-OBS}\xspace}

\newcommand{\FastVMethod}{FastV\textsubscript{\scriptsize ECCV'24}\,{\scriptsize\cite{chen2024fastv}}}
\newcommand{\PDropMethod}{PDrop\textsubscript{\scriptsize CVPR'25}\,{\scriptsize\cite{xing2024pyramiddrop}}}
\newcommand{\CDPrunerMethod}{CDPruner\textsubscript{\scriptsize NeurIPS'25}\,{\scriptsize\cite{zhang2025cdpruner}}}
\newcommand{\ERAPDNRMethod}{ERA-PD-NR\textsubscript{\scriptsize arXiv'26}\,{\scriptsize\cite{wangERA}}}


\title{VP-OBS: Visual Token Pruning with Multi-Objective Optimal Brain Surgeon}
\author{
Shiwen Wang$^{1}$ \hspace{0.75em}
Pengxiang Zhao$^{2}$ \hspace{0.75em}
Xing Li$^{2}$ \hspace{0.75em}
Xianzhi Yu$^{2}$ \hspace{0.75em}
Yaoyuan Wang$^{2}$ \hspace{0.75em}
Xiaoming Yuan$^{1}$\thanks{Corresponding author: \texttt{xmyuan@hku.hk}.} \\[4pt]
$^{1}$The University of Hong Kong \qquad
$^{2}$Huawei Technologies Ltd.
}

\begin{document}
\maketitle

\begin{abstract}
Visual token pruning reduces the prefill computation and KV-cache cost of multimodal language models, but selecting a compact subset alone does not account for changes in visual coverage and attention aggregation. We propose VP-OBS, which models visual token pruning as coupled selection and compensation through its structural correspondence with the deletion--compensation principle of Optimal Brain Surgeon (OBS). A shared reconstruction objective captures visual coverage, attention normalization, and the fixed-reference output response. For selection, conditional kernel coverage iteratively favors information not yet represented by the retained tokens and reduces the influence of dense, redundant visual directions. For compensation, a bound-constrained quadratic program computes positive reweighting coefficients that adjust attention contributions while preserving the original retained embeddings. We evaluate VP-OBS across model families, model sizes, and visual-token retention rates, with task comparisons and targeted analyses of selection and compensation. On Qwen3-VL-30B-A3B, VP-OBS achieves 84.36\% TextVQA accuracy at 50\% visual-token retention, compared with 84.72\% for the dense model, and 88.01\% POPE F1 at 25\% retention, compared with 88.60\% for the dense model. These results highlight the value of coupling token selection and compensation through a shared reconstruction objective for retaining useful visual information under limited token budgets.
\end{abstract}

\section{Introduction}
\label{sec:intro}

\begin{figure*}[!t]
\centering
\includegraphics[width=\linewidth]{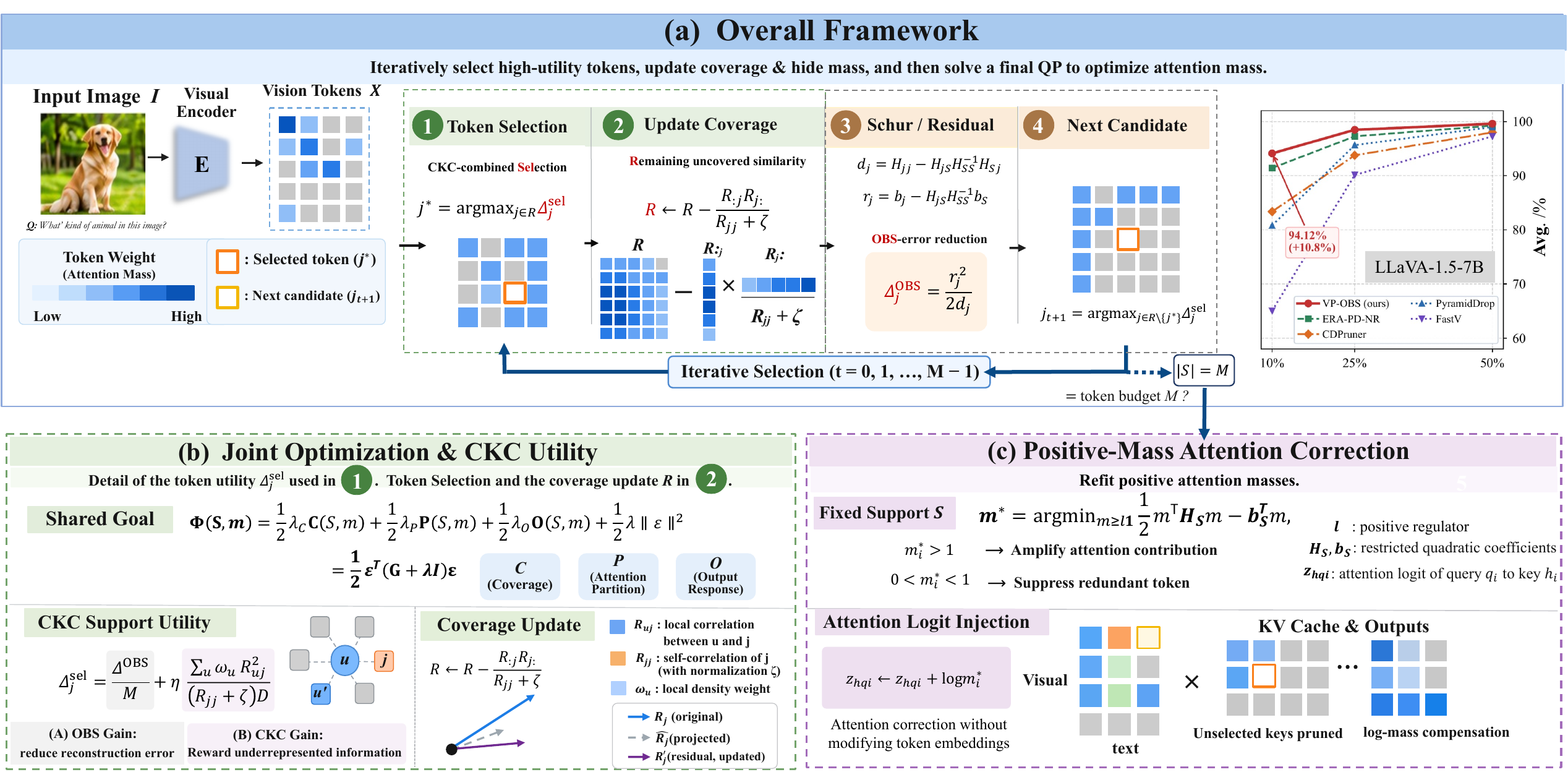}

\caption{\textbf{Overview of \ours}. (a) Given visual tokens and fixed-reference attention statistics, \ours\ performs two-stage token pruning: Conditional Kernel Coverage (CKC) selects an informative token subset, followed by positive-mass quadratic programming (QP) to compensate for removed tokens. (b) CKC combines OBS-inspired reconstruction gains with residual kernel coverage to discourage redundant token selection. (c) For the selected support, a bound-constrained QP computes positive attention masses, which are injected as additive log-biases into attention logits without modifying the retained visual embeddings.}
\label{fig:teaser}
\end{figure*}

Multimodal large language models (MLLMs) have demonstrated remarkable capabilities in visual understanding and reasoning~\cite{liu2023llava15,bai2025qwen3vl}. To capture fine-grained spatial details, modern MLLMs encode high-resolution images into hundreds or thousands of visual tokens. However, this visual token density imposes severe computational bottlenecks during inference: self-attention scales quadratically with sequence length, and lengthy visual key--value (KV) sequences inflate the KV cache, limiting batch throughput and long-context generation.

Post-training visual token pruning offers an appealing, training-free remedy by dynamically discarding redundant visual tokens during inference~\cite{chen2024fastv,xing2024pyramiddrop}. Broadly, visual token reduction operates along two interdependent axes: \emph{selection} (identifying an informative subset of tokens to retain) and \emph{compensation} (adjusting retained token contributions to counteract lost visual information). Existing methods treat these axes through disjoint, heuristic mechanisms. On the selection axis, methods rely on isolated scoring functions: FastV ranks tokens by accumulated decoder attention~\cite{chen2024fastv}, PyramidDrop applies depth-aware progressive discarding~\cite{xing2024pyramiddrop}, and CDPruner employs instruction-conditioned determinantal point processes~\cite{zhang2025cdpruner}. However, ranking tokens via isolated scores ignores how surviving tokens collectively reconstruct the visual feature space. On the compensation axis, discarding visual tokens distorts the attention normalization denominator, causing \emph{attention logit collapse}~\cite{wangERA}. Existing remedies mitigate this via ad hoc adjustments: ToMe adds cluster sizes to attention logits~\cite{bolya2023tome}, while ERA recycles discarded tokens into anchor centroids and injects a heuristic cluster bias~\cite{wangERA}. Crucially, existing approaches neither formally derive compensation from an underlying reconstruction objective, nor couple token selection with the capacity of surviving tokens to compensate for deletions.

In this work, we propose \ours, an optimization-grounded framework that formalizes visual token pruning through its structural correspondence with the deletion--compensation principle of Optimal Brain Surgeon (OBS)~\cite{hassibi1993obs}. In classical second-order weight pruning, zeroing a network weight is fundamentally accompanied by an optimal closed-form refitting of remaining parameters to minimize output perturbation. Transferring this principle to token reduction, pruning a subset of visual tokens should be coupled with an optimal reweighting of the attention contributions of surviving tokens under a shared quadratic reconstruction geometry.

We formulate a multi-objective reconstruction loss $\Phi(S, m)$ capturing three physical quantities perturbed by pruning: \emph{Visual Coverage} ($C$), measuring representation fidelity in a normalized feature--profile Gaussian kernel space; \emph{Attention Partition} ($P$), penalizing drift in attention normalization denominators; and \emph{Local Output Response} ($O$), bounding first-order value-weighted attention output perturbation. Combining these objectives yields a regularized Gram matrix $\mathsf{H} = G + \lambda I$, establishing a strictly convex quadratic geometry that couples support selection and mass compensation. 
To efficiently approximate the resulting joint optimization, we develop a two-stage algorithm: 
Stage~1 greedily selects an informative support $S$ via Conditional Kernel Coverage (CKC), penalizing dense redundancy; 
Stage~2 refits positive masses $m^\star\geq\ell\mathbf1$ via a bound-constrained QP, injecting $\log m_i^\star$ into attention logits to prevent attention collapse with zero feature distortion.
To thoroughly substantiate our framework, we conduct extensive evaluations across diverse MLLMs spanning the Qwen and LLaVA families from 4B to 30B parameters (LLaVA-1.5-7B/13B, Qwen3-VL-4B/8B/30B-A3B) across six multimodal benchmarks, complemented by
rigorous $21{,}579$-instance 
mechanistic ablations that validate our core optimization principles across scales.

Our principal contributions are summarized as follows:
\begin{itemize}[leftmargin=*,itemsep=0.5pt,topsep=1pt]
    \item \textbf{Unified OBS Pruning Principle:} We formalize visual token pruning as a coupled selection--compensation problem with a shared quadratic reconstruction geometry over coverage, attention partition, and local output invariance.
    \item \textbf{Staged Optimization with CKC:} We develop a two-stage algorithm combining Conditional Kernel Coverage (CKC) to mitigate redundant clustering, followed by an active-set QP computing exact positive compensating masses without modifying token features.
    \item \textbf{Competitive results across the evaluated model families:} On Qwen and LLaVA families (4B--30B) and six multimodal benchmarks, \ours\  establishes several Pareto frontiers over existing methods across evaluated sparsity regimes ($b \in \{0.50, 0.25, 0.10\}$). At extreme $10\%$ retention, \ours\ retains $94.12\%$ dense accuracy on LLaVA-1.5-7B and $85.08\%$ on Qwen3-VL-8B, corroborated by $21{,}579$-instance factorial ablations.
\end{itemize}

\section{Related Work}
\label{sec:related}
\paragraph{Visual token pruning in MLLMs.}
Vision transformers reduce sequence lengths via learned token sparsification (DynamicViT~\cite{rao2021dynamicvit}), attention-guided token fusion (EViT~\cite{liang2022evit}), and bipartite merging (ToMe~\cite{bolya2023tome}). For modern MLLMs, training-free pruning avoids costly fine-tuning: FastV~\cite{chen2024fastv} removes low-importance visual tokens based on decoder attention scores, PyramidDrop~\cite{xing2024pyramiddrop} introduces depth-aware drop schedules, CDPruner~\cite{zhang2025cdpruner} maximizes instruction-conditioned token diversity using determinantal point processes (DPPs), and ERA~\cite{wangERA} combines entropy-guided anchor selection with token recycling and attention rectification.
Although these methods leverage token importance or diversity-aware selection, they do not explicitly couple token selection with the collective reconstruction capability of retained tokens under a unified optimization objective.

\vspace{-1em}
\paragraph{Attention logit collapse and feature rectification.}
Discarding visual tokens drops the normalization sum $Z_{hq} = \sum_{i \in \mathcal{V}} \exp(z_{hqi}) + \sum_{t \in \mathcal{T}_q} \exp(z_{hqt})$, precipitating \emph{attention logit collapse}~\cite{wangERA}, weakening the contribution of retained visual keys. While ToMe~\cite{bolya2023tome} and ERA~\cite{wangERA} apply heuristic cluster-size offsets, they lack functional optimality, and feature recycling distorts pristine embeddings through weighted averaging. In contrast, \ours\ derives positive attention masses via a bound-constrained QP, injecting scalar log-masses directly into attention logits to eliminate collapse with zero feature distortion.
\vspace{-1em}
\paragraph{Second-order model compression and OBS.}
Second-order model compression originates from Optimal Brain Damage (OBD)~\cite{lecun1990optimal} and Optimal Brain Surgeon (OBS)~\cite{hassibi1993obs}, which showed that pruning a weight must be coupled with an analytical compensation update $\Delta w = -\frac{w_q}{[H^{-1}]_{qq}} H^{-1} e_q$ to minimize output perturbation. Modern methods extended OBS to layerwise quantization (OBC/OBQ~\cite{frantar2022obc}) and 175B LLM compression (GPTQ~\cite{frantar2023gptq}). However, this deletion--compensation duality has not been formulated for dynamic token pruning in MLLMs. \ours\ bridges this gap by unifying token selection and positive attention compensation under a shared quadratic reconstruction geometry.

\section{Method}
\label{sec:method}

\ours\ formalizes visual token pruning as a coupled optimization of support selection and positive mass compensation under a shared quadratic reconstruction objective (Figure~\ref{fig:teaser}(a)). We solve this problem in two stages: Stage~1 greedily selects an informative support $S$ ($|S|=K$) via Conditional Kernel Coverage (CKC), and Stage~2 refits strictly positive attention masses $m^\star \ge \ell \mathbf{1}$ on that fixed support via a bound-constrained Quadratic Program (QP).

\subsection{Problem Formulation}
\label{sec:formulation}
Let $x_i \in \mathbb{R}^{D_x}$, $i \in [N]$, denote visual token embeddings entering the multimodal decoder. We retain a support $S \subseteq [N]$ of size $K$ and assign each retained token a positive compensating mass $m_i > 0$. Let $\bar{m} \in \mathbb{R}^N$ extend these masses by zero outside $S$, and let $\epsilon = \bar{m} - \mathbf{1}$ represent deviations from the dense reference. Text tokens retain unit mass, and surviving visual tokens preserve their original embeddings without feature alteration.

Unlike pruning schemes requiring multiple front dense layers to accumulate statistics~\cite{chen2024fastv,xing2024pyramiddrop}, \ours\ evaluates reconstruction error and executes pruning directly at decoder Layer~0 ($\ell_{\mathrm{dense}}=0$). Let $\mathcal{Q}$ denote the set of $Q = |\mathcal{Q}|$ text query probes (prompt tokens causally attending to the visual prefix). For head $h \in [H]$ and probe $q \in \mathcal{Q}$, let $\mathcal{T}_q$ denote causal non-visual keys. With queries $\boldsymbol{q}_{hq}$, keys $\boldsymbol{k}_{ht}$, and values $\boldsymbol{v}_{ht} \in \mathbb{R}^d$, the Layer~0 reference attention affinities and outputs are:
\begin{equation}
    p_{hqt} = \frac{\exp(z_{hqt})}{Z_{hq}}, \quad o_{hq} = \sum_{i=1}^{N} a_{hqi} \boldsymbol{v}_{hi} + \sum_{t \in \mathcal{T}_q} p_{hqt} \boldsymbol{v}_{ht},
    \label{eq:dense-reference}
\end{equation}
where $Z_{hq} = \sum_{i=1}^N \exp(z_{hqi}) + \sum_{t \in \mathcal{T}_q} \exp(z_{hqt})$, $z_{hqt} = \boldsymbol{q}_{hq}^\top \boldsymbol{k}_{ht} / \sqrt{d}$, and $a_{hqi} = p_{hqi}$ denotes the visual attention slice. 
Token removal and reweighting affect three complementary aspects of reconstruction: 

\paragraph{Visual Coverage Reconstruction ($C$).}
Coverage penalizes the discrepancy between original tokens and the reweighted support in joint embedding and attention-profile space. For token $i$, $x_i$ represents semantic content and $y_i$ records its attention scores across heads. Their normalized concatenation forms $f_i = [\operatorname{norm}(x_i); \sqrt{\beta}\operatorname{norm}(y_i)]$ with $\beta = 0.25$. With bandwidth $\tau^2$ set to the median pairwise distance across visual tokens, the Gaussian kernel and coverage error are:
\begin{equation}
    \mathcal{K}_{ij} = \exp\left(-\frac{\|f_i - f_j\|_2^2}{2\tau^2}\right), \quad C(S, m) = \epsilon^\top \mathcal{K} \epsilon.
    \label{eq:coverage-error}
\end{equation}

\paragraph{Attention Partition Reconstruction ($P$).}
Discarding visual tokens diminishes the attention denominator $Z_{hq}$, causing attention logit collapse. The relative shift for head $h$ and probe $q$ is $c_{hq} = \sum_{i=1}^N \epsilon_i a_{hqi}$. Normalizing by the head-specific scale $s_h^P = \frac{1}{QN}\sum_{q,i} a_{hqi}^2$ (floored at $0.05\,\bar{s}^P$), the partition distortion is:
\begin{equation}
    P(S, m) = \frac{1}{HQ} \sum_{h=1}^H \sum_{q \in \mathcal{Q}} \frac{c_{hq}^2}{s_h^P}.
    \label{eq:partition-error}
\end{equation}

\paragraph{Local Output Reconstruction ($O$).}
Reweighting alters the head attention output. As derived in Supplementary Section~\ref{sec:supp-attention-reweighting}, the exact attention-output perturbation under mass reweighting is given by $\widehat{o}_{hq} - o_{hq} = \frac{u_{hq}}{1+c_{hq}}$, where $u_{hq} = \sum_i \epsilon_i a_{hqi} (\boldsymbol{v}_{hi} - o_{hq})$. Linearizing around the unit-mass reference with scale $s_h^O = \frac{1}{QN}\sum_{q,i} a_{hqi}^2 \|\boldsymbol{v}_{hi} - o_{hq}\|_2^2$, the output error is:
\begin{equation}
    O(S, m) = \frac{1}{HQ} \sum_{h=1}^H \sum_{q \in \mathcal{Q}} \frac{\|u_{hq}\|_2^2}{s_h^O}.
    \label{eq:output-error}
\end{equation}

\paragraph{Unified Quadratic Geometry.}
\ours\ unifies these three physical errors with an $\ell_2$ deviation penalty:
\begin{equation}
\begin{aligned}
    \Phi(S, m) ={}& \tfrac{1}{2}\lambda_C C(S,m) + \tfrac{1}{2}\lambda_P P(S,m) + \tfrac{1}{2}\lambda_O O(S,m) \\ {}& + \tfrac{1}{2}\lambda \|\epsilon\|_2^2,
    \label{eq:joint-objective}
\end{aligned}
\end{equation}
where $\lambda_C = \lambda_P = \lambda_O = 1$. This directly simplifies to $\Phi(S, m) = \frac{1}{2}\epsilon^\top (G + \lambda I)\epsilon$, where the Gram matrix $G \in \mathbb{R}^{N \times N}$ has entries:
\begin{equation}
\begin{aligned}
    G_{ij} ={}& \lambda_C \mathcal{K}_{ij} + \frac{\lambda_P}{HQ}\sum_{h,q} \frac{a_{hqi} a_{hqj}}{s_h^P} \\
    &{}+ \frac{\lambda_O}{HQ}\sum_{h,q} \frac{a_{hqi} a_{hqj} \langle \boldsymbol{v}_{hi} - o_{hq}, \boldsymbol{v}_{hj} - o_{hq} \rangle}{s_h^O}.
\end{aligned}
\label{eq:gram-matrix}
\end{equation}
With ridge damping $\lambda = 0.05 \max\{N^{-1}\operatorname{tr}(G), 10^{-12}\}$, $\mathsf{H} = G + \lambda I \succ 0$ is strictly positive definite, defining a positive-definite quadratic reconstruction objective that couples support selection and mass compensation.

\subsection{Two-Stage Optimization Algorithm}
\label{sec:algorithm}

\begin{algorithm}[t]
\caption{\ours: Token Pruning \& Attention Compensation}
\label{alg:vp-obs}
\footnotesize
\begin{algorithmic}[1]
\Require Tokens $\{x_i\}_{i=1}^N$, attention $\{a_{hqi}, \boldsymbol{v}_{hi}, o_{hq}\}$, budget $K$, params $\eta, \sigma, \zeta, \ell$.
\Ensure Retained support $S$ ($|S|=K$), log-attention mass biases $\{\Delta z_i\}_{i \in S}$.
\State Form representations $f_i$, Gram matrix $G$, $\mathsf{H} = G + \lambda I$, and vector $b = \mathsf{H} \mathbf{1}$.
\State Compute density weights $\omega_u$, normalizers $M, D$; init $S \gets \emptyset$, $R \gets \mathcal{K}$.
\State \textbf{/* Stage 1: Greedy Support Selection with CKC */}
\For{$t = 1$ \textbf{to} $K$}
    \State Compute Schur state $d_i, r_i, \Delta_i^{\mathrm{OBS}}$ for $i \notin S$ via Eq.~\eqref{eq:schur}.
    \State Evaluate CKC utility $\Delta_i^{\mathrm{sel}} = \frac{\Delta_i^{\mathrm{OBS}}}{M} + \eta \frac{\sum_u \omega_u R_{ui}^2}{(R_{ii}+\zeta)D}$.
    \State Select token $j^\star \gets \arg\max_{i \notin S} \Delta_i^{\mathrm{sel}}$, and set $S \gets S \cup \{j^\star\}$.
    \State Deflate residual kernel: $R \leftarrow R - \frac{R_{:j^\star} R_{j^\star:}}{R_{j^\star j^\star} + \zeta}$.
\EndFor
\State \textbf{/* Stage 2: Positive-Mass QP \& Attention Injection */}
\State Solve active-set QP on support: $m^\star \gets \arg\min_{m \ge \ell \mathbf{1}} \frac{1}{2} m^\top \mathsf{H}_S m - b_S^\top m$.
\State Compute log-mass biases $\Delta z_i \gets \log m_i^\star$ and inject: $z'_{hqi} \gets z_{hqi} + \Delta z_i$.
\State \Return Retained support $S$, log-mass biases $\{\Delta z_i\}_{i \in S}$.
\end{algorithmic}
\end{algorithm}

\paragraph{Stage 1: Support Selection via CKC.}
Defining linear vector $b = G \mathbf{1} + \lambda \mathbf{1}$, the unconstrained mass relaxation yields the OBS Schur state for candidate $i \notin S$:
\begin{equation}
\begin{aligned}
    & d_i = \mathsf{H}_{ii} - \mathsf{H}_{iS}\mathsf{H}_{SS}^{-1}\mathsf{H}_{Si}, \quad r_i = b_i - \mathsf{H}_{iS}\mathsf{H}_{SS}^{-1}b_S, \\
    & \Delta_i^{\mathrm{OBS}} = \frac{r_i^2}{2 d_i}.
\end{aligned}
\label{eq:schur}
\end{equation}
Pure OBS selection over-clusters in high-attention patches. To enforce comprehensive spatial coverage, Conditional Kernel Coverage (CKC) weights the residual kernel energy by inverse local density $\omega_u = \widetilde{\omega}_u / (N^{-1}\sum_v \widetilde{\omega}_v)$, where $\widetilde{\omega}_u = (\sum_v \mathcal{K}_{uv}^{1/\sigma})^{-1}$ ($\sigma = 0.25$). Initializing residual kernel $R = \mathcal{K}$, CKC computes the selection utility for candidate $i \notin S$:
\begin{equation}
    \Delta_i^{\mathrm{sel}} = \frac{\Delta_i^{\mathrm{OBS}}}{M} + \eta \, \frac{\sum_u \omega_u R_{ui}^2}{(R_{ii} + \zeta) D},
    \label{eq:ckc-score}
\end{equation}
where $M = \max_{j} \Delta_j^{\mathrm{OBS}}(\emptyset)$, $D = \sum_u \omega_u \mathcal{K}_{uu}$, $\eta=1$, and $\zeta=10^{-3}$. Upon selecting $j^\star = \arg\max_{i \notin S} \Delta_i^{\mathrm{sel}}$, the residual kernel is deflated via $R \leftarrow R - \frac{R_{:j^\star} R_{j^\star:}}{R_{j^\star j^\star} + \zeta}$ and the Schur state is updated iteratively until $|S|=K$.

\paragraph{Stage 2: Positive-Mass QP.}
With support $S$ fixed, \ours\ refits strictly positive compensating masses by solving the bound-constrained Quadratic Program:
\begin{equation}
    m^\star = \arg\min_{m \ge \ell \mathbf{1}} \tfrac{1}{2} m^\top \mathsf{H}_S m - b_S^\top m,
    \label{eq:qp}
\end{equation}
where $\mathsf{H}_S = G_{SS} + \lambda I$, $b_S = (G \mathbf{1})_S + \lambda \mathbf{1}_S$, and $\ell = 0.01$. Because $\mathsf{H}_S \succ 0$, Eq.~\eqref{eq:qp} is strictly convex and solved rapidly via active-set iterations~\cite{nocedal2006numerical}.

\paragraph{Log-Mass Attention Rectification.}
Each solved mass is injected as an additive scalar bias directly into the attention logits of retained visual key $i$:
\begin{equation}
    z'_{hqi} = z_{hqi} + \log m_i^\star, \quad \forall i \in S.
    \label{eq:logit-injection}
\end{equation}
This scalar log-bias persists across decoder layers and the KV cache, rectifying attention normalization while preserving original visual embeddings without feature distortion (Algorithm~\ref{alg:vp-obs}).

\subsection{Hardware-Efficient GPU Compilation}
\label{sec:implementation}
To translate our mathematical formulation into real-time acceleration, we implement \ours\ in three execution forms: an uncompiled reference, a fixed-workspace variant, and \resident. In the uncompiled version, GPU kernels compute candidate utilities and update the Schur state and residual kernel, but require per-step host--device scalar transfers to advance selection.
To eliminate host synchronization overhead, \resident\ preallocates fixed GPU tensor workspaces for maximum token capacities ($N_{\max}, K_{\max}$) and encapsulates iterative Schur updates, residual kernel deflation, and active-set QP into a single captured CUDA Graph execution plan. Once captured, subsequent pruning invocations execute entirely on the GPU without CPU intervention, reducing selector latency to just \textbf{4.51~ms} ($3.26\times$ faster than uncompiled execution). As verified in Supplementary Section~\ref{sec:supp-parity} and Table~\ref{tab:supp-parity}, both fixed-workspace and compiled implementations achieve exact bit-level support agreement with the uncompiled baseline across all configurations.

\section{Experiments}
\label{sec:experiments}
We evaluate \ours\ across diverse multimodal backbones and visual token budgets, analyze model generalization to smaller scales, assess extreme sparsity stress conditions, and benchmark selector and decoding hardware acceleration.
\begin{table*}[!t]
\centering\footnotesize
\caption{\textbf{Multimodal benchmark results on the Qwen3-VL family} (Qwen3-VL-30B-A3B and Qwen3-VL-8B) across requested token--layer budgets $b \in \{0.50, 0.25, 0.10\}$. Avg.\ reports dense-relative average retention across all six benchmarks. Bold and underline denote the best and second-best scores.}
\label{tab:main-results-qwen}
\setlength{\tabcolsep}{3pt}
\renewcommand{\arraystretch}{0.93}
\begin{tabular*}{\linewidth}{@{\extracolsep{\fill}}lrrrrrrr@{}}
\toprule
Method & MMStar & MME (P/C) & SQA & GQA & TextVQA & POPE & \textbf{Avg.} (\%)\\
\midrule
\rowcolor{black!8}\multicolumn{8}{c}{\textbf{Qwen3-VL-30B-A3B}}\\
Dense (full tokens) & 64.67 & 1749.3 / 680.0 & 95.79 & 64.63 & 84.72 & 88.60 & 100.00\\
\rowcolor{black!5}\multicolumn{8}{c}{\textit{Requested token--layer budget $b=0.50$}}\\
\FastVMethod & 56.00 & 1670.4 / 406.8 & 91.57 & 59.97 & 82.48 & 84.88 & 92.28\\
\CDPrunerMethod & \textbf{62.27} & 1624.1 / \underline{619.3} & \textbf{94.70} & 61.00 & 82.05 & 84.93 & 95.76\\
\ERAPDNRMethod & \underline{61.73} & \textbf{1766.3} / 617.1 & 92.46 & \underline{64.32} & \underline{84.22} & \underline{88.45} & \underline{98.15}\\
\PDropMethod & 55.00 & 1635.9 / 401.1 & 91.08 & 61.49 & 79.01 & 85.60 & 91.50\\
\textbf{VP-OBS (ours)} & \textbf{62.27} & \underline{1761.1} / \textbf{642.9} & \underline{94.65} & \textbf{64.40} & \textbf{84.36} & \textbf{88.66} & \textbf{98.89}\\
\rowcolor{black!5}\multicolumn{8}{c}{\textit{Requested token--layer budget $b=0.25$}}\\
\FastVMethod & 47.60 & 1464.1 / 298.6 & 87.06 & 54.59 & 72.01 & 75.18 & 81.90\\
\CDPrunerMethod & 54.93 & 1456.1 / \underline{577.5} & \textbf{91.08} & 57.13 & 76.60 & 78.77 & 88.58\\
\ERAPDNRMethod & \underline{57.00} & \underline{1717.3} / 548.9 & \underline{91.03} & \underline{63.02} & \underline{82.09} & \underline{87.98} & \underline{95.03}\\
\PDropMethod & 46.60 & 1419.1 / 292.5 & 83.49 & 55.83 & 54.85 & 74.38 & 77.46\\
\textbf{VP-OBS (ours)} & \textbf{59.07} & \textbf{1754.5} / \textbf{581.8} & 89.94 & \textbf{63.56} & \textbf{83.11} & \textbf{88.01} & \textbf{96.20}\\
\rowcolor{black!5}\multicolumn{8}{c}{\textit{Requested token--layer budget $b=0.10$}}\\
\FastVMethod & 36.80 & 946.2 / 229.3 & 77.00 & 44.12 & 29.93 & 38.02 & 55.36\\
\CDPrunerMethod & 46.67 & 1247.0 / \textbf{512.5} & 85.52 & 51.05 & 65.44 & 65.45 & 77.33\\
\ERAPDNRMethod & \textbf{52.27} & \underline{1614.4} / \underline{503.2} & \underline{86.37} & \underline{60.14} & \underline{75.33} & \textbf{85.05} & \underline{89.35}\\
\PDropMethod & 34.73 & 923.3 / 223.6 & 77.24 & 43.63 & 16.96 & 40.87 & 52.54\\
\textbf{VP-OBS (ours)} & \underline{52.00} & \textbf{1620.9} / 475.7 & \textbf{86.56} & \textbf{61.04} & \textbf{76.57} & \underline{83.65} & \textbf{89.39}\\
\midrule
\rowcolor{black!8}\multicolumn{8}{c}{\textbf{Qwen3-VL-8B}}\\
Dense (full tokens) & 64.93 & 1746.3 / 664.6 & 94.35 & 61.49 & 83.11 & 88.12 & 100.00\\
\rowcolor{black!5}\multicolumn{8}{c}{\textit{Requested token--layer budget $b=0.50$}}\\
\FastVMethod & 56.93 & 1704.9 / 491.4 & 89.94 & 58.20 & 78.10 & 86.37 & 93.46\\
\CDPrunerMethod & \underline{61.07} & 1688.3 / 588.2 & \underline{91.67} & 59.18 & 79.02 & \textbf{88.44} & 96.22\\
\ERAPDNRMethod & 60.13 & 1728.7 / \underline{605.4} & 90.33 & \underline{60.53} & \underline{80.75} & \underline{88.07} & \underline{96.78}\\
\PDropMethod & 59.07 & \underline{1736.4} / 540.4 & 88.89 & 59.60 & 78.88 & 88.02 & 95.23\\
\textbf{VP-OBS (ours)} & \textbf{61.67} & \textbf{1740.6} / \textbf{636.8} & \textbf{92.07} & \textbf{60.92} & \textbf{81.93} & 88.05 & \textbf{98.12}\\
\rowcolor{black!5}\multicolumn{8}{c}{\textit{Requested token--layer budget $b=0.25$}}\\
\FastVMethod & 48.93 & 1517.6 / 343.2 & 81.76 & 52.02 & 61.75 & 79.27 & 81.34\\
\CDPrunerMethod & 52.93 & 1583.5 / \textbf{520.4} & \underline{87.46} & 56.92 & 72.17 & 86.62 & 89.86\\
\ERAPDNRMethod & \underline{55.53} & \underline{1677.3} / 509.3 & 86.42 & \underline{58.92} & \underline{75.81} & \underline{87.77} & \underline{92.41}\\
\PDropMethod & 49.73 & 1516.4 / 325.4 & 82.55 & 53.12 & 59.73 & 81.65 & 81.90\\
\textbf{VP-OBS (ours)} & \textbf{58.53} & \textbf{1696.5} / \underline{513.9} & \textbf{88.15} & \textbf{59.33} & \textbf{78.08} & \textbf{87.93} & \textbf{94.24}\\
\rowcolor{black!5}\multicolumn{8}{c}{\textit{Requested token--layer budget $b=0.10$}}\\
\FastVMethod & 37.13 & 1015.0 / 298.2 & 75.01 & 42.37 & 26.76 & 55.49 & 59.21\\
\CDPrunerMethod & 45.93 & 1403.2 / \underline{433.2} & \textbf{83.19} & 51.74 & 58.76 & 80.73 & 80.26\\
\ERAPDNRMethod & \underline{47.47} & \underline{1496.5} / 382.9 & 81.01 & \underline{53.70} & \underline{60.24} & \underline{82.97} & \underline{81.81}\\
\PDropMethod & 36.93 & 1042.9 / 288.6 & 74.47 & 41.91 & 18.20 & 52.61 & 56.80\\
\textbf{VP-OBS (ours)} & \textbf{49.93} & \textbf{1573.1} / \textbf{437.1} & \underline{82.60} & \textbf{55.58} & \textbf{64.38} & \textbf{83.54} & \textbf{85.08}\\
\bottomrule
\end{tabular*}
\end{table*}

\begin{table*}[!t]
\centering\footnotesize
\caption{\textbf{Multimodal benchmark results on the LLaVA-1.5 family} (LLaVA-1.5-7B and LLaVA-1.5-13B) across requested token--layer budgets $b \in \{0.50, 0.25, 0.10\}$. Bold and underline denote the best and second-best scores.}
\label{tab:main-results-llava}
\setlength{\tabcolsep}{3pt}
\renewcommand{\arraystretch}{0.98}
\begin{tabular*}{\linewidth}{@{\extracolsep{\fill}}lrrrrrrr@{}}
\toprule
Method & MMStar & MME (P/C) & SQA & GQA & TextVQA & POPE & \textbf{Avg.} (\%)\\
\midrule
\rowcolor{black!8}\multicolumn{8}{c}{\textbf{LLaVA-1.5-7B}}\\
Dense (full) & 34.53 & 1489.2 / 318.2 & 68.57 & 61.57 & 45.86 & 82.73 & 100.00\\
\rowcolor{black!5}\multicolumn{8}{c}{\textit{Requested token--layer budget $b = 0.50$}}\\
\FastVMethod & \textbf{33.80} & 1440.5 / 302.9 & 68.67 & 59.17 & 45.17 & 78.18 & 97.26\\
\CDPrunerMethod & 32.87 & 1457.6 / \textbf{334.6} & 68.62 & 60.54 & 44.34 & 81.50 & 97.99\\
\ERAPDNRMethod & 32.93 & \textbf{1508.1} / \underline{329.3} & \underline{68.91} & \underline{61.05} & 44.65 & \textbf{83.94} & \underline{99.25}\\
\PDropMethod & \underline{33.53} & 1473.4 / 327.1 & 68.86 & 60.77 & \textbf{45.45} & 81.94 & 99.00\\
\textbf{VP-OBS (ours)} & \underline{33.53} & \underline{1505.8} / 320.7 & \textbf{69.21} & \textbf{61.39} & \underline{45.39} & \underline{82.57} & \textbf{99.60}\\
\rowcolor{black!5}\multicolumn{8}{c}{\textit{Requested token--layer budget $b = 0.25$}}\\
\FastVMethod & 31.67 & 1323.7 / 284.3 & \underline{68.77} & 54.71 & 42.85 & 64.19 & 90.14\\
\CDPrunerMethod & 33.00 & 1350.1 / 268.2 & 67.13 & 57.54 & 41.43 & 79.29 & 93.77\\
\ERAPDNRMethod & \textbf{33.80} & 1428.8 / \underline{306.1} & 68.22 & \underline{59.56} & 42.02 & \textbf{84.23} & \underline{97.26}\\
\PDropMethod & 32.27 & \underline{1437.4} / 284.6 & 68.57 & 58.88 & \textbf{43.90} & 77.56 & 95.64\\
\textbf{VP-OBS (ours)} & \underline{33.33} & \textbf{1493.3} / \textbf{334.3} & \textbf{68.86} & \textbf{60.78} & \underline{43.89} & \underline{81.36} & \textbf{98.47}\\
\rowcolor{black!5}\multicolumn{8}{c}{\textit{Requested token--layer budget $b = 0.10$}}\\
\FastVMethod & 27.47 & 825.0 / 230.4 & \textbf{69.11} & 43.60 & 27.32 & 17.48 & 65.04\\
\CDPrunerMethod & 31.13 & 1134.7 / 269.3 & 65.54 & 47.79 & 32.49 & 73.06 & 83.37\\
\ERAPDNRMethod & \textbf{32.87} & \underline{1318.8} / \underline{306.8} & 67.43 & \underline{54.93} & \underline{35.85} & \textbf{80.81} & \underline{91.42}\\
\PDropMethod & 30.80 & 1172.5 / 274.6 & 68.32 & 51.23 & 30.84 & 54.14 & 80.80\\
\textbf{VP-OBS (ours)} & \underline{32.80} & \textbf{1428.3} / \textbf{341.4} & \underline{68.47} & \textbf{59.01} & \textbf{38.12} & \underline{76.95} & \textbf{94.12}\\
\midrule
\rowcolor{black!8}\multicolumn{8}{c}{\textbf{LLaVA-1.5-13B}}\\
Dense (full) & 34.33 & 1481.2 / 269.6 & 72.19 & 63.07 & 48.96 & 88.65 & 100.00\\
\rowcolor{black!5}\multicolumn{8}{c}{\textit{Requested token--layer budget $b = 0.50$}}\\
\FastVMethod & 34.20 & 1476.0 / 284.3 & 72.43 & 62.03 & 48.32 & 87.10 & 99.30\\
\CDPrunerMethod & 33.13 & 1313.3 / \textbf{303.9} & \textbf{72.73} & 59.78 & 47.05 & 87.28 & 96.50\\
\ERAPDNRMethod & 34.67 & 1429.1 / 273.6 & 72.43 & 62.58 & 48.10 & \textbf{89.05} & 99.41\\
\PDropMethod & \textbf{35.27} & \textbf{1485.3} / 274.3 & 72.14 & \textbf{62.90} & \textbf{48.90} & 88.15 & \textbf{100.37}\\
\textbf{VP-OBS (ours)} & \underline{35.20} & 1466.9 / 280.7 & 72.38 & \underline{62.85} & \underline{48.63} & \underline{88.71} & \underline{100.28}\\
\rowcolor{black!5}\multicolumn{8}{c}{\textit{Requested token--layer budget $b = 0.25$}}\\
\FastVMethod & 33.33 & 1429.6 / \textbf{305.0} & \textbf{73.13} & 58.59 & 44.84 & 81.45 & 95.64\\
\CDPrunerMethod & 33.80 & 860.3 / 280.4 & 68.52 & 44.54 & 36.36 & 72.60 & 80.88\\
\ERAPDNRMethod & \textbf{34.47} & 1283.5 / 285.0 & 71.29 & 59.78 & 44.69 & \underline{87.11} & 95.51\\
\PDropMethod & 33.40 & \textbf{1456.7} / 271.8 & \underline{72.43} & \underline{61.48} & \textbf{47.72} & 86.83 & \underline{98.21}\\
\textbf{VP-OBS (ours)} & \underline{34.07} & \underline{1445.6} / \underline{297.5} & 72.24 & \textbf{62.31} & \underline{47.35} & \textbf{88.98} & \textbf{99.12}\\
\rowcolor{black!5}\multicolumn{8}{c}{\textit{Requested token--layer budget $b = 0.10$}}\\
\FastVMethod & 30.93 & 1179.9 / 300.4 & \underline{72.58} & 50.07 & 30.95 & 63.17 & 81.51\\
\CDPrunerMethod & 31.33 & 618.2 / 220.0 & 64.70 & 34.24 & 21.27 & 68.93 & 67.37\\
\ERAPDNRMethod & \underline{32.93} & 1127.2 / 262.1 & 70.75 & 54.54 & \underline{38.84} & \underline{81.41} & 88.49\\
\PDropMethod & 32.33 & \underline{1361.3} / \textbf{312.5} & \textbf{72.93} & \underline{55.50} & 35.03 & 78.18 & \underline{89.76}\\
\textbf{VP-OBS (ours)} & \textbf{35.20} & \textbf{1440.4} / 297.9 & 71.49 & \textbf{61.07} & \textbf{40.76} & \textbf{86.78} & \textbf{96.47}\\
\bottomrule
\end{tabular*}
\end{table*}

\subsection{Experimental Setting}
\label{sec:exp-setting}
\paragraph{Models and benchmarks.}
We evaluate \ours\ across seven representative MLLM backbones spanning distinct architectures and scales: Qwen3-VL-30B-A3B, Qwen3-VL-8B, and Qwen3-VL-4B~\cite{bai2025qwen3vl}, LLaVA-1.5-7B and LLaVA-1.5-13B~\cite{liu2023llava15}, LLaVA-NeXT-7B~\cite{liu2024llavanext}, and NEO-2B~\cite{Diao2025NEO}. Evaluations cover six standard multimodal benchmarks: MMStar~\cite{chen2024mmstar}, MME Perception and Cognition~\cite{fu2023mme}, ScienceQA (SQA)~\cite{lu2022scienceqa}, GQA~\cite{hudson2019gqa}, TextVQA~\cite{singh2019textvqa}, and POPE~\cite{li2023pope}. We report standard accuracy for MMStar, SQA, and GQA, VQA score for TextVQA, F1 for POPE, and cumulative points for MME.
\vspace{-1em}
\paragraph{Comparison baselines.}
We delineate two distinct token reduction paradigms: \emph{Clean Token Pruning} (preserving embeddings without feature merging) and \emph{Feature Recycling} (aggregating unselected features into centroids). For rigorous evaluation under the clean pruning regime, we benchmark against state-of-the-art training-free schemes: FastV~\cite{chen2024fastv}, PyramidDrop (PDrop)~\cite{xing2024pyramiddrop}, CDPruner~\cite{zhang2025cdpruner}, and ERA-PD-NR, our clean implementation of ERA~\cite{wangERA} retaining original embeddings with entropy-derived cluster masses. \textsc{Joint} serves as our ablation baseline using only OBS selection.

\paragraph{Budgets and evaluation metrics.}
Following standard practice, we evaluate weighted visual token budgets $b \in \{0.50, 0.25, 0.10\}$, where $b = \sum_{\ell=1}^{L} N_\ell / (L N)$, with $L$ decoder depth, $N$ original tokens, and $N_\ell$ retained count at layer $\ell$. VP-OBS, Joint, CDPruner, and ERA-PD-NR retain $K = bN$ tokens across layers, while FastV and PyramidDrop follow their layerwise dropping schedules. To assess holistic retention, we report the dense-relative average performance: $$\mathrm{Avg.}(\%) = \frac{100}{|\mathcal{B}|} \sum_{j \in \mathcal{B}} \frac{s_j}{s_j^{\mathrm{dense}}},$$ where $s_j$ and $s_j^{\mathrm{dense}}$ denote pruned and dense scores on benchmark $j$.

\subsection{Main Benchmark Comparison}
\label{sec:exp-main-results}
Tables~\ref{tab:main-results-qwen} and \ref{tab:main-results-llava} present task retention across four model backbones spanning $b \in \{0.50, 0.25, 0.10\}$. On most of the budgets and backbones, \ours\  establishes top-tier accuracy, maintaining clear superiority at extreme sparsity ($b=0.10$). Besides, \ours's advantage is orthogonal to feature aggregation: while main tables benchmark clean pruning with zero feature distortion for fair comparison, we evaluated when feature recycling is enabled and find that \ours\ + Recycle achieves \textbf{92.87\%} retention (Supplementary Table~\ref{tab:supp-factorial}), outperforming full ERA with recycling (\textbf{91.99\%}, $+0.88\%$) and establishing a $+3.40\%$ lead on MMStar ($26.07\%$ vs.\ $22.67\%$).

\vspace{-1em}
\paragraph{Resilience under extreme pruning ($b=0.10$).}
Discarding $90\%$ of visual tokens severely starves attention denominators in heuristic selectors: FastV drops to $55.36\%$ on Qwen-30B and $65.04\%$ on LLaVA-7B, while CDPruner reaches $77.33\%$ and $83.37\%$. In stark contrast, \ours\ maintains \textbf{89.39\%} on Qwen3-VL-30B-A3B, \textbf{85.08\%} on Qwen-8B, \textbf{94.12\%} on LLaVA-7B (vs.\ ERA-PD-NR $91.42\%$, CDPruner $83.37\%$, FastV $65.04\%$), and \textbf{96.47\%} on LLaVA-13B, confirming that quadratic positive-mass compensation prevents attention collapse.
\vspace{-0.5em}
\paragraph{Moderated retention ($b \in \{0.50, 0.25\}$).}
At $b=0.50$, \ours\ preserves near-lossless performance: retaining $98.89\%$ on Qwen-30B, $98.12\%$ on Qwen-8B, and matching dense accuracy on LLaVA ($99.60\%$ on 7B, $100.28\%$ on 13B). At $b=0.25$ ($75\%$ tokens discarded), \ours\ maintains commanding leads ($96.20\%$ on Qwen-30B, $94.24\%$ on Qwen-8B, $98.47\%$ on LLaVA-7B, $99.12\%$ on LLaVA-13B), outperforming CDPruner across all backbones by up to $+18.2\%$.

\vspace{-1em}
\paragraph{Per-benchmark task resilience.}
Individual benchmark categories exhibit distinct sensitivities:
(i)~\emph{Reasoning (MMStar):} On Qwen-30B, \ours\ retains $59.07\%$ at $b=0.25$ and $52.00\%$ at $b=0.10$ (vs.\ $36.80\%$ FastV, $46.67\%$ CDPruner).
(ii)~\emph{Text QA (TextVQA):} \ours\ retains $76.57\%$ on Qwen-30B and $38.12\%$ on LLaVA-7B at $b=0.10$ (vs.\ $29.93\%$ and $27.32\%$ for FastV), preserving delicate text cues.
(iii)~\emph{Hallucination (POPE):} \ours\ scores $83.65\%$ on Qwen-30B and $76.95\%$ on LLaVA-7B at $b=0.10$, proving quadratic logit rectification prevents spurious hallucinations.

\subsection{Generalization and Extreme Sparsity}
\label{sec:exp-generalization}
\paragraph{Generalization across model scales.}
On compact backbones (Qwen3-VL-4B and encoder-free NEO-2B, Supplementary Table~\ref{tab:supp-generalization}), \ours\ achieves $98.04\%$, $93.64\%$, and $81.87\%$ average retention across $b \in \{0.50, 0.25, 0.10\}$ on Qwen3-VL-4B, outperforming ERA-PD-NR ($96.68\%$, $91.98\%$, $80.51\%$) and CDPruner ($94.11\%$, $84.31\%$, $68.97\%$). On NEO-2B, \ours\ preserves $98.32\%$, $93.31\%$, and $79.11\%$, demonstrating strong architectural generalizability.
\vspace{-1em}
\paragraph{Extreme sparsity stress testing.}
Under ultra-sparse regimes $r \in \{0.05, 0.01\}$ ($95\%$ and $99\%$ visual tokens pruned, Supplementary Table~\ref{tab:supp-stress}), \ours\ preserves $70.22\%$ on Qwen-8B at $r=0.05$ vs.\ $52.26\%$ for FastV. Coupled with feature recycling (\ours\ + ERA recycle), retention reaches $81.94\%$ at $r=0.05$ and $53.96\%$ at $r=0.01$ on Qwen-30B, showing how second-order compensation synergizes with recycling under severe sparsity.

\begin{table}[t]
\centering\footnotesize
\caption{\textbf{Hardware Efficiency} (Qwen3-VL-8B, MMStar, $r=0.25$). Compiled execution eliminates host synchronization, achieving a $3.26\times$ selector speedup, $1.10\times$ decode acceleration, and $3.8\times$ KV cache reduction.}
\label{tab:efficiency-unified}
\setlength{\tabcolsep}{4pt}
\renewcommand{\arraystretch}{0.95}
\begin{tabular*}{\linewidth}{@{\extracolsep{\fill}}lrrr@{}}
\toprule
Method & \makecell{Hot Sel.\\(ms)} & \makecell{Decode\\(ms/tok)} & \makecell{KV Cache\\(GB)}\\
\midrule
Dense (Full) & -- & 42.07 & 0.993\\
Joint (ref.) & 14.71 & \textbf{38.13} & \textbf{0.259}\\
VP-OBS & 14.71 & 39.61 & \textbf{0.259}\\
\textbf{Compiled (ours)} & \textbf{4.51} & \textbf{38.13} & \textbf{0.259}\\
\bottomrule
\end{tabular*}
\end{table}
\subsection{Hardware Efficiency and Latency}
\label{sec:exp-efficiency}
We benchmark selector execution and autoregressive decoding efficiency across all 1,500 MMStar instances using Qwen3-VL-8B at $r=0.25$. As reported in Table~\ref{tab:efficiency-unified}, \resident\ reduces median hot-call selector latency to \textbf{4.51~ms} (P90: 9.66~ms), achieving a \textbf{3.26$\times$ speedup} over uncompiled VP-OBS ($14.71$~ms) by eliminating host--device kernel launch synchronization.
During autoregressive decoding, pruning $75\%$ of visual tokens reduces per-token decode latency from $42.07$~ms to \textbf{38.13~ms} ($1.10\times$ speedup) and compresses the peak prefill KV cache footprint from $0.993$~GB to \textbf{0.259~GB} ($3.8\times$ reduction) with bit-exact generation,  expanding maximum serving batch capacity and generation throughput.
\section{Analysis}
\label{sec:analysis}

\begin{table*}[t]
\centering\footnotesize
\setlength{\belowcaptionskip}{0pt} 
\caption{\textbf{Step-by-step component ablation ladder on Qwen3-VL-4B} at $10\%$ token retention ($b=0.10$). Starting from the naive baseline (ERA selector + Unit mass), each architectural component is cumulatively integrated. $\Delta_{\mathrm{cum}}$ reports cumulative performance gain over the baseline across $21{,}579$ evaluated instances. Bold denotes best performance.}
\label{tab:ablation-ladder}
\setlength{\tabcolsep}{4pt}
\renewcommand{\arraystretch}{0.88}
\begin{tabular*}{\linewidth}{@{\extracolsep{\fill}}ccccrrrrrr@{}}
\toprule
\multicolumn{4}{c}{\textbf{Integrated Architectural Components}} & \multicolumn{4}{c}{\textbf{Individual Benchmark Metrics}} & \multicolumn{2}{c}{\textbf{Overall Retention}}\\
\cmidrule(lr){1-4} \cmidrule(lr){5-8} \cmidrule(lr){9-10}
Kernel $\mathcal{K}$ & Schur $\Delta^{\mathrm{OBS}}$ & QP Mass $m^\star$ & Feature Recycle & MMStar & MME (Perc.) & POPE (F1) & GQA & \textbf{Weighted Avg.} (\%) & $\Delta_{\mathrm{cum}}$\\
\midrule
\rowcolor{black!8}\multicolumn{10}{c}{\textbf{Dense Reference (100\% visual tokens)}}\\
-- & -- & -- & -- & 33.20 & 1682.7 & 89.20 & 61.96 & 100.00 & --\\
\midrule
$-$ & $-$ & $-$ & $-$ & 20.20 & 1460.8 & 82.78 & 55.04 & 87.61 & \textit{baseline}\\
$-$ & $\checkmark$ & $-$ & $-$ & 21.73 & 1430.2 & 81.17 & 55.41 & 87.65 & +0.04\\
$\checkmark$ & $\checkmark$ & $-$ & $-$ & 23.13 & 1495.7 & 82.93 & 56.77 & 90.12 & \textbf{+2.51}\\
$\checkmark$ & $\checkmark$ & $\checkmark$ & $-$ & \textbf{25.60} & \underline{1536.5} & \underline{83.18} & \underline{57.12} & \underline{91.29} & \textbf{+3.68}\\
$\checkmark$ & $\checkmark$ & $\checkmark$ & $\checkmark$ & \textbf{26.07} & \textbf{1596.6} & \textbf{85.48} & \textbf{57.62} & \textbf{92.87} & \textbf{+5.26}\\
\bottomrule
\end{tabular*}
\vspace{-2pt}
\end{table*}

\begin{figure}[t]
\centering
\setlength{\abovecaptionskip}{1pt} 
\includegraphics[width=\linewidth]{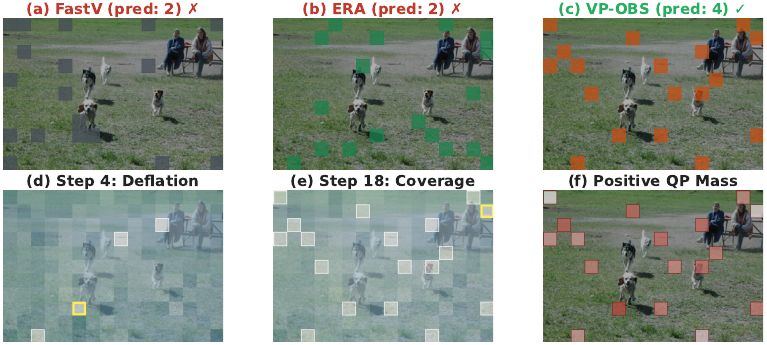}
\vspace{-6pt}
\caption{\textbf{Qualitative mechanism visualization on Qwen3-VL-8B} (MMStar \#412, $b=0.10$, $K=18/176$, GT: 4 dogs). (a)--(c) Baselines cluster on central dogs (predicting 2), whereas \ours\ captures all 4 dogs. (d)--(e) CKC residual deflation enforces uniform coverage. (f) Active-set QP rectifies attention without feature distortion.}
\label{fig:qualitative-case}

\vspace{-4pt}
\end{figure}

\subsection{Mechanism Decomposition Setting}
\label{sec:analysis-setting}
To isolate support selection, mass compensation, and feature recycling, we evaluate an aggressive $10\%$ retention budget ($b=0.10$) on Qwen3-VL-4B-Instruct~\cite{bai2025qwen3vl} across four complete standard benchmarks totaling $21{,}579$ instances: MMStar ($1{,}500$)~\cite{chen2024mmstar}, MME Perception ($2{,}374$)~\cite{fu2023mme}, POPE ($5{,}127$)~\cite{li2023pope}, and GQA TestDev Balanced ($12{,}578$)~\cite{hudson2019gqa}. All conditions share identical prompts, greedy decoding (up to 128 new tokens), and random seeds. Retention is measured by the sample-weighted metric $\mathrm{Avg}_{m} = 100 \sum_{j \in \mathcal{B}} N_j (S_{m,j}/S_{\mathrm{Dense},j}) / \sum_{j \in \mathcal{B}} N_j$.

\subsection{Component-wise Ablation Ladder}
\label{sec:analysis-ladder}
Starting from the naive baseline (ERA anchor selection with unit mass), Table~\ref{tab:ablation-ladder} traces the step-by-step progression toward \ours, and Figure~\ref{fig:qualitative-case} visualizes the corresponding visual mechanism:
\textbf{(1)~Baseline ($87.61\%$):} Unweighted ERA anchor selection suffers a severe $12.39\%$ drop, collapsing MMStar ($20.20\%$ vs.\ $33.20\%$ dense).
\textbf{(2)~+ Schur Gain ($\Delta^{\mathrm{OBS}}$, $+0.04\%$):} Greedy OBS error reduction alone (\textsc{Joint}) yields virtually no gain ($87.65\%$), as unconstrained Schur gains over-cluster in foreground patches.
\textbf{(3)~+ Conditional Kernel Coverage ($\mathcal{K}$, $+2.51\%$):} Inverse-density kernel deflation (Eq.~\eqref{eq:ckc-score}) improves retention to $90.12\%$ by penalizing redundant cluster density to uncover diverse features (MMStar $+1.40\%$, GQA $+1.36\%$).
\textbf{(4)~+ Bound-Constrained QP Mass ($m^\star$, $+3.68\%$):} Active-set QP mass refitting with logit injection $\log m_i^\star$ rescues attention normalization without feature distortion, driving MMStar to $25.60\%$ and retention to $91.29\%$.
\textbf{(5)~+ Feature Recycling ($+5.26\%$):} Aggregating unselected token semantics into retained centroids pushes performance to \textbf{92.87\%} ($+5.26\%$ cumulative gain).

\subsection{Mechanism Insights and Factorial Analysis}
\label{sec:analysis-factors}
To systematically examine the contributions and interactions of these components, we evaluate the complete $3 \times 3 \times 2 = 18$ full-factorial matrix across all $21{,}579$ instances (Supplementary Table~\ref{tab:supp-factorial}). Primary insights emerge:
\vspace{-0.9em}
\paragraph{Coverage-driven selection dominates first-order retention.}
Token selection exerts the primary impact on multimodal fidelity (Supplementary Table~\ref{tab:supp-factorial}). Under clean pruning, pairing \textsc{Ours-QP} with \textsc{CKC} yields $91.29\%$ retention vs.\ $88.90\%$ for \textsc{Joint} ($+2.39\%$) and $88.60\%$ for \textsc{ERA} ($+2.69\%$), reaching $25.60\%$ on MMStar ($+2.40\%$) and $57.12\%$ on GQA ($+1.90\%$). Across all 18 arms, \textsc{CKC} averages \textbf{91.66\%} vs.\ $90.04\%$ (\textsc{ERA}) and $89.74\%$ (\textsc{Joint}), supporting the effectiveness of inverse-density kernel coverage in mitigating redundant token selection.
\vspace{-0.9em}
\paragraph{Bound-constrained QP attention refitting rescues normalization collapse.}
Unit masses bottleneck capability, averaging $89.62\%$. Discarding $90\%$ of visual tokens depletes the attention denominator; bound-constrained QP refitting mitigates this by optimizing strictly positive compensating masses ($m_i^\star \ge \ell = 0.01$) for retained tokens, reaching a marginal mean of \textbf{90.89\%} ($+1.27\%$). The lower bound $m_i^\star \ge 0.01$ is essential to guarantee real-valued log-mass biases ($\log m_i^\star \in \mathbb{R}$), cleanly absorbing lost attention energy into positive key weights.
\vspace{-0.9em}
\paragraph{Zero-distortion clean pruning vs.\ feature recycling trade-off.}
Comparing Panels~A and~B highlights the trade-off between clean pruning and feature aggregation: preserving pristine visual embeddings, clean \textsc{CKC} + \textsc{Ours-QP} achieves \textbf{91.29\%} retention via pure selection and scalar logit biasing. When feature aggregation is permissible, recycling unselected semantics into centroids delivers an orthogonal $+1.1\%$ to $+3.3\%$ boost (marginal mean: \textbf{91.71\%} vs.\ $89.25\%$, $+2.46\%$), reaching \textbf{92.87\%}.
\vspace{-0.9em}
\paragraph{Cross-benchmark task vulnerability spectrum.}
Across $21{,}579$ instances, distinct task sensitivities emerge: multi-hop reasoning (MMStar) suffers the steepest drop under naive pruning ($33.20\% \to 20.20\%$), where CKC coverage recovers accuracy to $23.13\%$ and QP refitting drives it to $25.60\%$ ($+5.40\%$ clean recovery); spatial QA (GQA) benefits from kernel dispersion ($55.04\% \to 57.12\%$); while POPE ($81.17\% \to 85.48\%$) and MME ($1596.6$, $94.88\%$) exhibit robust retention.
\vspace{-0.9em}
\paragraph{Persistence of log-mass bias across decoder layers.}
Injecting scalar log-mass biases $\log m_i^\star$ into key logits ($z'_{hqi} = z_{hqi} + \log m_i^\star$) permanently rectifies attention normalization across subsequent decoder layers and autoregressive KV steps without runtime re-estimation.
\vspace{-0.9em}
\paragraph{Mechanistic qualitative analysis and dynamic kernel deflation.}
Figure~\ref{fig:qualitative-case} visualizes token selection on Qwen3-VL-8B for MMStar \#412 (counting: \emph{``How many dogs are there?''}, GT: 4) at $b=0.10$ ($K=18/176$). Heuristic baselines (FastV, CDPruner, ERA) over-cluster on central dogs and miss peripheral ones, failing (predicting 2 dogs). Conversely, \ours's CKC (Figure~\ref{fig:qualitative-case}(d)--(e)) captures all four dogs even with $10\%$ tokens. Active-set QP refits strictly positive masses ($m^\star \in [1.0, 15.34]$, Figure~\ref{fig:qualitative-case}(f)), rectifying attention normalization without feature distortion. Furthermore, Layer-0 pruning slashes peak KV cache from $31.9$ (no prune) to $9.7$~MiB ($-70\%$) with only $4.51$~ms compiled selector overhead (Supplementary  Table \ref{tab:supp-case-hardware}).
\vspace{-1.0em}
\paragraph{Distributional fidelity via first-token KL alignment.}
Across $119{,}286$ paired executions on MMStar and POPE, we evaluate the median next-token KL divergence $D_{\mathrm{KL}}(P_{\mathrm{Dense}} \,\|\, P_{\mathrm{Pruned}})$ to isolate immediate predictive distortion. Mass compensation consistently reduces next-token divergence: at $b=0.10$, Ours-QP reduces MMStar KL by $34\%$ ($0.175 \to 0.115$) and POPE KL by $3\times$ ($2.67\times 10^{-5} \to 8.68\times 10^{-6}$). At $b=0.25$, Ours-QP achieves the lowest KL across all selectors ($0.0243$--$0.0262$), corroborating that quadratic attention reweighting restores alignment with dense predictions (Supplementary Section~\ref{sec:supp-kl-attribution}).

\section{Conclusion and Limitations}
\label{sec:conclusion}

In this work, we introduced \ours, formalizing visual token pruning through the deletion--compensation principle of Optimal Brain Surgeon (OBS). By unifying token removal and attention compensation under quadratic geometry, \ours\ couples Conditional Kernel Coverage (CKC) with active-set quadratic programming to compute positive compensating attention masses without distorting visual embeddings. Compiled into a GPU-resident CUDA Graph, \resident\ cuts latency to $4.51$~ms ($3.26\times$ speedup). On several evaluated backbones, \ours\ defines Pareto frontiers, retaining $94.12\%$ accuracy at $10\%$ retention on LLaVA-1.5-7B, corroborated by $21{,}579$-instance factorial ablations.
Extending second-order pruning to long video models presents promising future research.


{\small
\bibliographystyle{ieeenat_fullname}
\bibliography{references}
}
\clearpage

\maketitlesupplementary
\appendix

\section{Supplementary Materials}
\label{sec:supplementary-materials}
\renewcommand{\thetable}{S\arabic{table}}
\setcounter{table}{0}
\renewcommand{\thefigure}{S\arabic{figure}}
\setcounter{figure}{0}

\subsection{Model Generalization across Scales}
\label{sec:supp-generalization}

\begin{table*}[!t]
\centering\small
\caption{Model generalization results on NEO-2B and Qwen3-VL-4B across MMStar, TextVQA, and POPE.}\label{tab:supp-generalization}
\setlength{\tabcolsep}{4pt}
\renewcommand{\arraystretch}{1.03}
\begin{tabular*}{\linewidth}{@{\extracolsep{\fill}}lrrrr@{}}
\toprule
Method & MMStar & TextVQA & POPE & Avg. (\%)\\
\midrule
\rowcolor{black!8}\multicolumn{5}{c}{\textbf{NEO-2B}}\\
Dense (full) & 53.87 & 70.60 & 86.71 & 100.00\\
\rowcolor{black!5}\multicolumn{5}{c}{\textit{Requested ratio $r=0.50$}}\\
\multicolumn{5}{l}{\textit{Native pruning schedules}}\\
\FastVMethod & \underline{48.80} & \textbf{48.21} & \underline{84.17} & \textbf{85.32}\\
\CDPrunerMethod & \textbf{48.87} & \underline{47.71} & 83.83 & \underline{84.99}\\
\PDropMethod & 46.80 & 43.08 & \textbf{85.16} & 82.03\\
\multicolumn{5}{l}{\textit{Layer-12 pruning, final $K/N=r$}}\\
\ERAPDNRMethod$^{\dagger}$ & \underline{51.20} & \underline{67.69} & \underline{86.24} & \underline{96.79}\\
\textbf{VP-OBS$^{\dagger}$ (ours)} & \textbf{52.13} & \textbf{69.25} & \textbf{86.78} & \textbf{98.32}\\
\rowcolor{black!5}\multicolumn{5}{c}{\textit{Requested ratio $r=0.25$}}\\
\multicolumn{5}{l}{\textit{Native pruning schedules}}\\
\FastVMethod & \underline{41.13} & \underline{27.11} & \textbf{75.80} & \underline{67.39}\\
\CDPrunerMethod & \textbf{42.13} & \textbf{29.92} & 74.95 & \textbf{69.01}\\
\PDropMethod & 40.20 & 21.62 & \underline{75.72} & 64.19\\
\multicolumn{5}{l}{\textit{Layer-12 pruning, final $K/N=r$}}\\
\ERAPDNRMethod$^{\dagger}$ & \underline{45.87} & \underline{60.84} & \underline{84.86} & \underline{89.73}\\
\textbf{VP-OBS$^{\dagger}$ (ours)} & \textbf{49.07} & \textbf{63.70} & \textbf{85.51} & \textbf{93.31}\\
\rowcolor{black!5}\multicolumn{5}{c}{\textit{Requested ratio $r=0.10$}}\\
\multicolumn{5}{l}{\textit{Native pruning schedules}}\\
\FastVMethod & \underline{31.47} & \underline{12.26} & \underline{46.44} & \underline{43.11}\\
\CDPrunerMethod & \textbf{35.27} & \textbf{15.51} & \textbf{54.11} & \textbf{49.95}\\
\PDropMethod & 30.33 & 11.87 & 40.56 & 39.97\\
\multicolumn{5}{l}{\textit{Layer-12 pruning, final $K/N=r$}}\\
\ERAPDNRMethod$^{\dagger}$ & \underline{40.80} & \textbf{48.01} & \underline{76.27} & \underline{77.23}\\
\textbf{VP-OBS$^{\dagger}$ (ours)} & \textbf{44.13} & \underline{45.05} & \textbf{79.43} & \textbf{79.11}\\
\midrule
\rowcolor{black!8}\multicolumn{5}{c}{\textbf{Qwen3-VL-4B}}\\
Dense (full) & 62.67 & 81.56 & 89.10 & 100.00\\
\rowcolor{black!5}\multicolumn{5}{c}{\textit{Token--layer budget $b=0.50$}}\\
\FastVMethod & 55.73 & \underline{79.45} & 86.89 & 94.62\\
\CDPrunerMethod & 57.20 & 76.04 & 87.15 & 94.11\\
\ERAPDNRMethod & \underline{58.40} & 79.31 & \underline{88.77} & \underline{96.68}\\
\PDropMethod & 56.53 & 76.62 & 86.86 & 93.88\\
\textbf{VP-OBS (ours)} & \textbf{60.33} & \textbf{79.86} & \textbf{89.04} & \textbf{98.04}\\
\rowcolor{black!5}\multicolumn{5}{c}{\textit{Token--layer budget $b=0.25$}}\\
\FastVMethod & 46.13 & 67.39 & 79.60 & 81.86\\
\CDPrunerMethod & 49.40 & 67.48 & 81.41 & 84.31\\
\ERAPDNRMethod & \underline{53.80} & \underline{73.76} & \textbf{88.79} & \underline{91.98}\\
\PDropMethod & 44.07 & 57.80 & 74.64 & 74.98\\
\textbf{VP-OBS (ours)} & \textbf{56.00} & \textbf{75.90} & \underline{87.77} & \textbf{93.64}\\
\rowcolor{black!5}\multicolumn{5}{c}{\textit{Token--layer budget $b=0.10$}}\\
\FastVMethod & 34.07 & 15.48 & 28.58 & 35.14\\
\CDPrunerMethod & 41.33 & 50.74 & 70.16 & 68.97\\
\ERAPDNRMethod & \underline{46.67} & \underline{59.97} & \textbf{83.34} & \underline{80.51}\\
\PDropMethod & 34.53 & 15.56 & 13.40 & 29.74\\
\textbf{VP-OBS (ours)} & \textbf{47.73} & \textbf{62.31} & \underline{82.90} & \textbf{81.87}\\
\bottomrule
\end{tabular*}
\end{table*}

Table~\ref{tab:supp-generalization} details task retention on compact backbones (NEO-2B and Qwen3-VL-4B) across MMStar, TextVQA, and POPE.
For NEO-2B ($L=40$), the first 12 layers are maintained dense ($\ell_{\mathrm{dense}}=12$) as required by its native embedding stack, and pruning is executed at layer boundary~12 with final retention ratio $r = K/N \in \{0.50, 0.25, 0.10\}$, yielding actual token--layer compute ratios of $\frac{12 + 28r}{40}$ ($65.0\%$, $47.5\%$, and $37.0\%$).
For Qwen3-VL-4B, pruning operates at layer boundary~0 ($\ell_{\mathrm{dense}}=0$), where token--layer compute budget $b$ and final retention $r=K/N$ coincide identically. Evaluations follow the official VLMEvalKit protocol with $2048$ new tokens and chat template prompt formatting; under this unconstrained decoding horizon, chain-of-thought reasoning unfolds completely, yielding $62.67\%$ dense MMStar accuracy. Across all budgets, \ours\ consistently outperforms previous pruning baselines, achieving $98.04\%$ on Qwen3-VL-4B at $b=0.50$ and $98.32\%$ on NEO-2B.

\subsection{Extreme Sparsity Stress Evaluation}
\label{sec:supp-stress}
Table~\ref{tab:supp-stress} reports stress-testing evaluations at extreme retention ratios $r \in \{0.05, 0.01\}$ on Qwen3-VL-30B-A3B and Qwen3-VL-8B, discarding $95\%$ and $99\%$ of visual tokens.

\begin{table*}[!t]
\centering\small
\caption{Extreme-retention results at final $K/N=0.05$ and $0.01$ across MMStar, TextVQA, and POPE.}\label{tab:supp-stress}
\setlength{\tabcolsep}{4pt}
\renewcommand{\arraystretch}{1.03}
\begin{tabular*}{\linewidth}{@{\extracolsep{\fill}}lrrrr@{}}
\toprule
Method & MMStar & TextVQA & POPE & Avg. (\%)\\
\midrule
\rowcolor{black!8}\multicolumn{5}{c}{\textbf{Qwen3-VL-30B-A3B}}\\
Dense (full) & 64.67 & 84.72 & 88.60 & 100.00\\
\rowcolor{black!5}\multicolumn{5}{c}{\textit{Final retention $r=0.05$}}\\
\FastVMethod & 35.47 & 22.86 & 31.67 & 39.19\\
\CDPrunerMethod & 40.87 & 53.72 & 52.09 & 61.80\\
\ERAPDNRMethod & \underline{46.13} & \underline{66.27} & \underline{75.51} & \underline{78.27}\\
\PDropMethod & 36.07 & 29.17 & 35.04 & 43.25\\
\textbf{VP-OBS (ours)} & 45.80 & 64.15 & 75.22 & 77.15\\
\quad\textit{+ ERA recycle} & \textbf{48.47} & \textbf{66.87} & \textbf{81.46} & \textbf{81.94}\\
\rowcolor{black!5}\multicolumn{5}{c}{\textit{Final retention $r=0.01$}}\\
\FastVMethod & 30.53 & 9.56 & 2.50 & 20.44\\
\CDPrunerMethod & 32.73 & \underline{31.34} & 24.52 & 38.43\\
\ERAPDNRMethod & 36.07 & \textbf{35.95} & 30.95 & \underline{44.38}\\
\PDropMethod & 30.33 & 9.64 & 4.43 & 21.09\\
\textbf{VP-OBS (ours)} & \underline{37.53} & 24.07 & \underline{37.17} & 42.80\\
\quad\textit{+ ERA recycle} & \textbf{39.13} & 29.39 & \textbf{59.06} & \textbf{53.96}\\
\midrule
\rowcolor{black!8}\multicolumn{5}{c}{\textbf{Qwen3-VL-8B}}\\
Dense (full) & 64.93 & 83.11 & 88.12 & 100.00\\
\rowcolor{black!5}\multicolumn{5}{c}{\textit{Final retention $r=0.05$}}\\
\FastVMethod & 37.33 & 28.37 & 57.40 & 52.26\\
\CDPrunerMethod & 41.67 & 45.64 & 70.72 & 66.45\\
\ERAPDNRMethod & 41.33 & 46.57 & 71.82 & 67.06\\
\PDropMethod & 37.40 & 21.47 & 55.96 & 48.98\\
\textbf{VP-OBS (ours)} & \underline{42.80} & \underline{47.89} & \underline{76.77} & \underline{70.22}\\
\quad\textit{+ ERA recycle} & \textbf{45.60} & \textbf{54.18} & \textbf{82.45} & \textbf{76.33}\\
\rowcolor{black!5}\multicolumn{5}{c}{\textit{Final retention $r=0.01$}}\\
\FastVMethod & 30.20 & 10.09 & 46.07 & 36.98\\
\CDPrunerMethod & 33.80 & \underline{19.09} & \underline{54.18} & \underline{45.50}\\
\ERAPDNRMethod & 32.13 & 18.62 & 34.76 & 37.11\\
\PDropMethod & 31.20 & 9.20 & 46.55 & 37.31\\
\textbf{VP-OBS (ours)} & \underline{35.13} & 16.91 & 52.41 & 44.64\\
\quad\textit{+ ERA recycle} & \textbf{36.67} & \textbf{20.32} & \textbf{69.92} & \textbf{53.42}\\
\bottomrule
\end{tabular*}
\end{table*}

\subsection{Token--Layer Budget, Final Retention, and Front Dense Layers}
\label{sec:supp-final-retention}
We delineate two distinct retention metrics frequently conflated in visual token pruning literature:
\begin{enumerate}[leftmargin=1.5em,noitemsep]
    \item \textbf{Token--layer compute budget ($b$):} Defined as $b = \frac{1}{LN}\sum_{\ell=1}^L N_\ell$, where $L$ is total decoder depth, $N$ is initial visual token count, and $N_\ell$ is visual token count active at layer $\ell$. This metric directly reflects prefill visual computational FLOPs ($\mathrm{FLOPs}_{\mathrm{visual}} \propto bLN$).
    \item \textbf{Final retention ratio ($r$ or $K/N$):} Defined as $r = N_L / N = K / N$, the fraction of visual tokens retained at the final layer ($L$). This metric directly dictates peak visual KV cache memory footprint during autoregressive generation ($\mathrm{KV}_{\mathrm{visual}} \propto rN$).
\end{enumerate}

\paragraph{Pruning layer and front dense layers.}
For single-boundary layer-0 pruning methods (\ours, \joint, CDPruner, and ERA-PD-NR), visual tokens are pruned immediately before decoder layer~0 without front dense layers ($\ell_{\mathrm{dense}}=0$). Retaining $K = bN$ tokens across all layers gives $N_\ell = K$ for every $\ell \in [1, L]$, yielding exact mathematical equivalence between the compute budget and final retention: $b \equiv r \equiv K/N$. Prefill visual FLOPs and generation visual KV cache are both compressed by exactly $(1-b)$.

In contrast, heuristic attention-gathering methods require front dense layers to accumulate token statistics before pruning:
\begin{itemize}[leftmargin=1.5em,noitemsep]
    \item \textbf{FastV~\cite{chen2024fastv}} preserves $\ell_{\mathrm{dense}}=2$ front dense layers (layers 0 and 1) with all $N$ tokens, pruning at layer~2 to retain $K$ tokens in layers $2 \dots L-1$. To meet an overall token--layer budget $b = \frac{2N + (L-2)K}{LN}$, the remaining layers must prune to $K = N \cdot \frac{Lb - 2}{L - 2}$, which yields a strictly lower final retention: $r = \frac{b - 2/L}{1 - 2/L} < b$. For example, at $b=0.10$ on LLaVA-1.5-7B ($L=32$), FastV retains only $r = \frac{3.2 - 2}{30} = 4.00\%$ visual tokens in its KV cache (Table~\ref{tab:supp-retention-llava15}), suffering denominator starvation.
    \item \textbf{PyramidDrop~\cite{xing2024pyramiddrop}} incorporates $\ell_{\mathrm{dense}}=2$ front dense layers and drops tokens progressively across stages $(2, 12, 24)$. Meeting budget $b$ forces final retention $r = n_3/N \ll b$ (e.g., $0.17\%$ at $b=0.10$ on LLaVA-1.5-7B).
\end{itemize}
Tables~\ref{tab:supp-retention-qwen}, \ref{tab:supp-retention-llava15}, and \ref{tab:supp-retention-next7b} document the empirical measured mean final visual-token retention percentages across all evaluated backbones and benchmarks. Entries are percentages averaged across instances. A dash indicates unavailable metadata.

\begin{table*}[!t]
\centering\small
\caption{Mean final visual-token retention (\%) for Qwen comparisons at requested token--layer budgets $b$.}\label{tab:supp-retention-qwen}
\setlength{\tabcolsep}{2pt}
\begin{tabular*}{\linewidth}{@{\extracolsep{\fill}}llrrrrrrr@{}}
\toprule
Model & Method & $b$ & MMStar & MME & SQA & GQA & TextVQA & POPE\\
\midrule
Qwen3-VL-30B-A3B & \FastVMethod & 0.50 & 47.76 & 47.85 & 47.88 & 47.74 & 47.79 & 47.74\\
Qwen3-VL-30B-A3B & \CDPrunerMethod & 0.50 & 49.99 & 50.00 & 50.03 & 50.00 & 50.00 & 50.00\\
Qwen3-VL-30B-A3B & \ERAPDNRMethod & 0.50 & 49.99 & 50.00 & 50.03 & 50.00 & 50.00 & 50.00\\
Qwen3-VL-30B-A3B & \PDropMethod & 0.50 & 36.30 & 36.24 & 36.35 & 36.29 & 36.44 & 36.28\\
Qwen3-VL-30B-A3B & VP-OBS (ours) & 0.50 & 49.99 & 50.00 & 50.03 & 50.00 & 50.00 & 50.00\\
Qwen3-VL-30B-A3B & \FastVMethod & 0.25 & 21.79 & 21.71 & 21.78 & 21.79 & 21.74 & 21.79\\
Qwen3-VL-30B-A3B & \CDPrunerMethod & 0.25 & 25.02 & 25.01 & 25.04 & 25.00 & 25.00 & 25.00\\
Qwen3-VL-30B-A3B & \ERAPDNRMethod & 0.25 & 25.02 & 25.01 & 25.04 & 25.00 & 25.00 & 25.00\\
Qwen3-VL-30B-A3B & \PDropMethod & 0.25 & 10.64 & 10.62 & 10.88 & 10.61 & 10.63 & 10.61\\
Qwen3-VL-30B-A3B & VP-OBS (ours) & 0.25 & 25.02 & 25.01 & 25.04 & 25.00 & 25.00 & 25.00\\
Qwen3-VL-30B-A3B & \FastVMethod & 0.10 & 6.01 & 6.06 & 5.89 & 6.05 & 6.10 & 6.05\\
Qwen3-VL-30B-A3B & \CDPrunerMethod & 0.10 & 10.03 & 10.02 & 9.94 & 9.99 & 10.00 & 9.99\\
Qwen3-VL-30B-A3B & \ERAPDNRMethod & 0.10 & 10.03 & 10.02 & 9.94 & 9.99 & 10.00 & 9.99\\
Qwen3-VL-30B-A3B & \PDropMethod & 0.10 & 1.08 & 0.92 & 1.28 & 0.86 & 0.85 & 0.85\\
Qwen3-VL-30B-A3B & VP-OBS (ours) & 0.10 & 10.03 & 10.02 & 9.94 & 9.99 & 10.00 & 9.99\\
\midrule
Qwen3-VL-8B & \FastVMethod & 0.50 & -- & -- & -- & -- & -- & --\\
Qwen3-VL-8B & \CDPrunerMethod & 0.50 & -- & -- & -- & -- & -- & --\\
Qwen3-VL-8B & \ERAPDNRMethod & 0.50 & 49.99 & 50.00 & 50.03 & 50.00 & 50.00 & 50.00\\
Qwen3-VL-8B & \PDropMethod & 0.50 & -- & -- & -- & -- & -- & --\\
Qwen3-VL-8B & VP-OBS (ours) & 0.50 & 49.99 & 50.00 & 50.03 & 50.00 & 50.00 & 50.00\\
Qwen3-VL-8B & \FastVMethod & 0.25 & -- & -- & -- & -- & -- & --\\
Qwen3-VL-8B & \CDPrunerMethod & 0.25 & -- & -- & -- & -- & -- & --\\
Qwen3-VL-8B & \ERAPDNRMethod & 0.25 & 25.02 & 25.01 & 25.04 & 25.00 & 25.00 & 25.00\\
Qwen3-VL-8B & \PDropMethod & 0.25 & -- & -- & -- & -- & -- & --\\
Qwen3-VL-8B & VP-OBS (ours) & 0.25 & 25.02 & 25.01 & 25.04 & 25.00 & 25.00 & 25.00\\
Qwen3-VL-8B & \FastVMethod & 0.10 & -- & -- & -- & -- & -- & --\\
Qwen3-VL-8B & \CDPrunerMethod & 0.10 & -- & -- & -- & -- & -- & --\\
Qwen3-VL-8B & \ERAPDNRMethod & 0.10 & 10.03 & 10.02 & 9.94 & 9.99 & 10.00 & 9.99\\
Qwen3-VL-8B & \PDropMethod & 0.10 & -- & -- & -- & -- & -- & --\\
Qwen3-VL-8B & VP-OBS (ours) & 0.10 & 10.03 & 10.02 & 9.94 & 9.99 & 10.00 & 9.99\\
\bottomrule\end{tabular*}\end{table*}

\begin{table*}[!t]
\centering\small
\caption{Mean final visual-token retention (\%) on LLaVA-1.5 at requested budgets $b$.}\label{tab:supp-retention-llava15}
\setlength{\tabcolsep}{2pt}\renewcommand{\arraystretch}{1.04}
\begin{tabular*}{\linewidth}{@{\extracolsep{\fill}}llrrrrrrr@{}}
\toprule
Model & Method & $b$ & MMStar & MME & SQA & GQA & TextVQA & POPE\\
\midrule
LLaVA-1.5-7B & \FastVMethod & 0.50 & 46.70 & 46.70 & 46.70 & 46.70 & 46.70 & 46.70\\
LLaVA-1.5-7B & \CDPrunerMethod & 0.50 & 50.00 & 50.00 & 50.00 & 50.00 & 50.00 & 50.00\\
LLaVA-1.5-7B & \ERAPDNRMethod & 0.50 & 50.00 & 50.00 & 50.00 & 50.00 & 50.00 & 50.00\\
LLaVA-1.5-7B & \PDropMethod & 0.50 & 28.12 & 28.12 & 28.12 & 28.12 & 28.12 & 28.12\\
LLaVA-1.5-7B & VP-OBS (ours) & 0.50 & 50.00 & 50.00 & 50.00 & 50.00 & 50.00 & 50.00\\
LLaVA-1.5-7B & \FastVMethod & 0.25 & 19.97 & 19.97 & 19.97 & 19.97 & 19.97 & 19.97\\
LLaVA-1.5-7B & \CDPrunerMethod & 0.25 & 25.00 & 25.00 & 25.00 & 25.00 & 25.00 & 25.00\\
LLaVA-1.5-7B & \ERAPDNRMethod & 0.25 & 25.00 & 25.00 & 25.00 & 25.00 & 25.00 & 25.00\\
LLaVA-1.5-7B & \PDropMethod & 0.25 & 5.38 & 5.38 & 5.38 & 5.38 & 5.38 & 5.38\\
LLaVA-1.5-7B & VP-OBS (ours) & 0.25 & 25.00 & 25.00 & 25.00 & 25.00 & 25.00 & 25.00\\
LLaVA-1.5-7B & \FastVMethod & 0.10 & 3.99 & 3.99 & 3.99 & 3.99 & 3.99 & 3.99\\
LLaVA-1.5-7B & \CDPrunerMethod & 0.10 & 10.07 & 10.07 & 10.07 & 10.07 & 10.07 & 10.07\\
LLaVA-1.5-7B & \ERAPDNRMethod & 0.10 & 10.07 & 10.07 & 10.07 & 10.07 & 10.07 & 10.07\\
LLaVA-1.5-7B & \PDropMethod & 0.10 & 0.17 & 0.17 & 0.17 & 0.17 & 0.17 & 0.17\\
LLaVA-1.5-7B & VP-OBS (ours) & 0.10 & 10.07 & 10.07 & 10.07 & 10.07 & 10.07 & 10.07\\
\midrule
LLaVA-1.5-13B & \FastVMethod & 0.50 & 47.40 & 47.40 & 47.40 & 47.40 & 47.40 & 47.40\\
LLaVA-1.5-13B & \CDPrunerMethod & 0.50 & 50.00 & 50.00 & 50.00 & 50.00 & 50.00 & 50.00\\
LLaVA-1.5-13B & \ERAPDNRMethod & 0.50 & 50.00 & 50.00 & 50.00 & 50.00 & 50.00 & 50.00\\
LLaVA-1.5-13B & \PDropMethod & 0.50 & 33.16 & 33.16 & 33.16 & 33.16 & 33.16 & 33.16\\
LLaVA-1.5-13B & VP-OBS (ours) & 0.50 & 50.00 & 50.00 & 50.00 & 50.00 & 50.00 & 50.00\\
LLaVA-1.5-13B & \FastVMethod & 0.25 & 21.01 & 21.01 & 21.01 & 21.01 & 21.01 & 21.01\\
LLaVA-1.5-13B & \CDPrunerMethod & 0.25 & 25.00 & 25.00 & 25.00 & 25.00 & 25.00 & 25.00\\
LLaVA-1.5-13B & \ERAPDNRMethod & 0.25 & 25.00 & 25.00 & 25.00 & 25.00 & 25.00 & 25.00\\
LLaVA-1.5-13B & \PDropMethod & 0.25 & 8.33 & 8.33 & 8.33 & 8.33 & 8.33 & 8.33\\
LLaVA-1.5-13B & VP-OBS (ours) & 0.25 & 25.00 & 25.00 & 25.00 & 25.00 & 25.00 & 25.00\\
LLaVA-1.5-13B & \FastVMethod & 0.10 & 5.38 & 5.38 & 5.38 & 5.38 & 5.38 & 5.38\\
LLaVA-1.5-13B & \CDPrunerMethod & 0.10 & 10.07 & 10.07 & 10.07 & 10.07 & 10.07 & 10.07\\
LLaVA-1.5-13B & \ERAPDNRMethod & 0.10 & 10.07 & 10.07 & 10.07 & 10.07 & 10.07 & 10.07\\
LLaVA-1.5-13B & \PDropMethod & 0.10 & 0.52 & 0.52 & 0.52 & 0.52 & 0.52 & 0.52\\
LLaVA-1.5-13B & VP-OBS (ours) & 0.10 & 10.07 & 10.07 & 10.07 & 10.07 & 10.07 & 10.07\\
\bottomrule\end{tabular*}\end{table*}

\begin{table*}[!t]
\centering\small
\caption{Mean final visual-token retention (\%) on LLaVA-NeXT-7B at requested budgets $b$.}\label{tab:supp-retention-next7b}
\setlength{\tabcolsep}{2pt}\renewcommand{\arraystretch}{1.04}
\begin{tabular*}{\linewidth}{@{\extracolsep{\fill}}llrrrrrrr@{}}
\toprule
Model & Method & $b$ & MMStar & MME & SQA & GQA & TextVQA & POPE\\
\midrule
LLaVA-NeXT-7B & \FastVMethod & 0.50 & 46.67 & 46.67 & 46.67 & 46.67 & 46.67 & 46.67\\
LLaVA-NeXT-7B & \CDPrunerMethod & 0.50 & 50.00 & 50.00 & 50.00 & 50.00 & 50.00 & 50.00\\
LLaVA-NeXT-7B & \ERAPDNRMethod & 0.50 & 50.00 & 50.00 & 50.00 & 50.00 & 50.00 & 50.00\\
LLaVA-NeXT-7B & \PDropMethod & 0.50 & 28.29 & 28.29 & 28.30 & 28.27 & 28.28 & 28.27\\
LLaVA-NeXT-7B & VP-OBS (ours) & 0.50 & 50.00 & 50.00 & 50.00 & 50.00 & 50.00 & 50.00\\
LLaVA-NeXT-7B & \FastVMethod & 0.25 & 20.00 & 20.00 & 20.00 & 20.00 & 20.00 & 20.00\\
LLaVA-NeXT-7B & \CDPrunerMethod & 0.25 & 25.00 & 25.00 & 25.00 & 25.00 & 25.00 & 25.00\\
LLaVA-NeXT-7B & \ERAPDNRMethod & 0.25 & 25.00 & 25.00 & 25.00 & 25.00 & 25.00 & 25.00\\
LLaVA-NeXT-7B & \PDropMethod & 0.25 & 5.54 & 5.53 & 5.55 & 5.53 & 5.53 & 5.53\\
LLaVA-NeXT-7B & VP-OBS (ours) & 0.25 & 25.00 & 25.00 & 25.00 & 25.00 & 25.00 & 25.00\\
LLaVA-NeXT-7B & \FastVMethod & 0.10 & 4.00 & 4.00 & 4.00 & 3.99 & 3.99 & 3.99\\
LLaVA-NeXT-7B & \CDPrunerMethod & 0.10 & 10.00 & 10.00 & 9.99 & 9.99 & 9.99 & 9.99\\
LLaVA-NeXT-7B & \ERAPDNRMethod & 0.10 & 10.00 & 10.00 & 9.99 & 9.99 & 9.99 & 9.99\\
LLaVA-NeXT-7B & \PDropMethod & 0.10 & 0.14 & 0.15 & 0.13 & 0.17 & 0.16 & 0.17\\
LLaVA-NeXT-7B & VP-OBS (ours) & 0.10 & 10.00 & 10.00 & 9.99 & 9.99 & 9.99 & 9.99\\
\bottomrule\end{tabular*}\end{table*}

\subsection{Attention Changes Under Mass Reweighting}
\label{sec:supp-attention-reweighting}
Using the reference quantities defined in Section~\ref{sec:method}, the attention partition after visual token removal and mass reweighting is
\begin{equation}
\begin{aligned}
    \widehat Z_{hq}(S,m) &= \sum_{i\in S}m_i\exp(z_{hqi}) + \sum_{t\in\mathcal{T}_q}\exp(z_{hqt}) \\
    &= Z_{hq}\left(1+\sum_i\epsilon_i a_{hqi}\right) = Z_{hq}(1+c_{hq}).
\end{aligned}
\end{equation}
The reweighted output therefore equals
\begin{equation}
    \widehat o_{hq}(S,m) = \frac{\sum_{i\in S}m_i a_{hqi}v_{hi} + \sum_{t\in\mathcal{T}_q}p_{hqt}v_{ht}}{1+c_{hq}}.
\end{equation}
Subtracting the dense reference output gives the exact finite-change identity:
\begin{equation}
\begin{aligned}
    \widehat o_{hq}-o_{hq} &= \frac{\sum_i\epsilon_i a_{hqi}v_{hi}-c_{hq}o_{hq}}{1+c_{hq}} \\
    &= \frac{\sum_i\epsilon_i a_{hqi}(v_{hi}-o_{hq})}{1+c_{hq}} = \frac{u_{hq}}{1+c_{hq}}.
\end{aligned}
\end{equation}
These equalities hold with the reference queries, keys, and values fixed. At the dense unit-mass reference ($\bar m=\mathbf{1}$), $c_{hq}=0$ and $u_{hq}=0$, which yields
\begin{equation}
    \left.\frac{\partial\widehat o_{hq}}{\partial m_i}\right|_{\bar m=\mathbf{1}} = a_{hqi}(v_{hi}-o_{hq}).
\end{equation}
The output error term $O(S,m)$ uses the squared norm of this first-order output variation, normalized by the dense reference column energies.

\subsection{Full-Factorial Mechanism Decomposition}
\label{sec:supp-factorial}
Table~\ref{tab:supp-factorial} documents the complete $3 \times 3 \times 2 = 18$ configuration matrix evaluated on Qwen3-VL-4B across $21{,}579$ full-split instances under $10\%$ visual token retention ($b=0.10$, pruning before decoder layer~0).
All 18 arms and the dense reference were evaluated under the diagnostic mechanism protocol using greedy decoding up to 128 new tokens to make the $4.1 \times 10^5$ model executions tractable. Because Qwen3-VL-4B-Instruct frequently produces extended multi-token reasoning traces before answering, instances on MMStar are often truncated at 128 tokens, resulting in a lower dense reference ($33.20\%$) compared to the unconstrained 2048-token official protocol in Table~\ref{tab:supp-generalization} ($62.67\%$). In contrast, short-answer benchmarks (POPE, MME Perception, GQA) are completely unaffected. Because all conditions share this exact execution boundary, the measured relative gains ($\Delta_{\mathrm{Unit}}$) provide strictly paired, unconfounded mechanism comparisons.

\begin{table*}[!t]
\centering\small
\caption{\textbf{Full-factorial mechanism decomposition of visual token pruning on Qwen3-VL-4B} under the diagnostic mechanism protocol ($b=0.10$, greedy decoding up to 128 new tokens). Evaluated across $21{,}579$ full-split examples on four benchmarks. Partitioned by feature recycling to contrast clean token pruning (Panel~A) against anchor feature aggregation (Panel~B). Rows are grouped by selection mechanism. Bold and underline denote best and second-best entries within each panel. $\Delta_{\mathrm{Unit}}$ explicitly measures the marginal gain achieved by mass compensation over unweighted unit mass within each selection group. The bottom panel summarizes the orthogonal marginal main effects across all 18 conditions.}
\label{tab:supp-factorial}
\setlength{\tabcolsep}{5pt}
\renewcommand{\arraystretch}{1.08}
\begin{tabular*}{\linewidth}{@{\extracolsep{\fill}}llrrrrrr@{}}
\toprule
Selection Mechanism & Mass Compensation & MMStar & MME (Perc.) & POPE (F1) & GQA & \textbf{Weighted Avg.} (\%) & $\Delta_{\mathrm{Unit}}$\\
\midrule
\rowcolor{black!8}\multicolumn{8}{c}{\textbf{Dense Reference (100\% visual tokens)}}\\
-- & -- & 33.20 & 1682.7 & 89.20 & 61.96 & 100.00 & --\\
\midrule
\rowcolor{black!5}\multicolumn{8}{c}{\textbf{Panel A: Without Feature Recycling (Zero Feature Distortion / Clean Token Pruning)}}\\
\multirow{3}{*}{\textbf{CKC (ours)}} 
 & \textbf{Ours-QP (ours)} & \textbf{25.60} & \underline{1536.5} & \underline{83.18} & \underline{57.12} & \underline{91.29} & \textbf{+1.17}\\
 & ERA Mass                & \underline{25.07} & \textbf{1540.5} & \textbf{83.24} & \textbf{57.38} & \textbf{91.47} & +1.35\\
 & Unit Mass               & 23.13 & 1495.7 & 82.93 & 56.77 & 90.12 & \textit{ref.}\\
\cmidrule{1-8}
\multirow{3}{*}{\textbf{Joint}} 
 & Ours-QP (ours)          & 24.53 & 1480.2 & 81.47 & 55.68 & 88.90 & \textbf{+1.25}\\
 & ERA Mass                & 23.00 & 1459.5 & 81.41 & 55.73 & 88.47 & +0.82\\
 & Unit Mass               & 21.73 & 1430.2 & 81.17 & 55.41 & 87.65 & \textit{ref.}\\
\cmidrule{1-8}
\multirow{3}{*}{\textbf{ERA}} 
 & Ours-QP (ours)          & 23.20 & 1480.0 & 83.04 & 55.22 & 88.60 & +0.99\\
 & ERA Mass                & 22.60 & 1490.9 & 83.87 & 55.60 & 89.12 & \textbf{+1.51}\\
 & Unit Mass               & 20.20 & 1460.8 & 82.78 & 55.04 & 87.61 & \textit{ref.}\\
\midrule
\rowcolor{black!5}\multicolumn{8}{c}{\textbf{Panel B: With Feature Recycling (Anchor Feature Aggregation)}}\\
\multirow{3}{*}{\textbf{CKC (ours)}} 
 & \textbf{Ours-QP (ours)} & \textbf{26.07} & \textbf{1596.6} & 85.48 & \underline{57.62} & \textbf{92.87} & \textbf{+1.42}\\
 & ERA Mass                & \underline{24.60} & \underline{1585.1} & 85.55 & \textbf{57.88} & \underline{92.75} & +1.30\\
 & Unit Mass               & 22.80 & 1532.0 & 85.19 & 57.37 & 91.45 & \textit{ref.}\\
\cmidrule{1-8}
\multirow{3}{*}{\textbf{Joint}} 
 & Ours-QP (ours)          & 24.67 & 1565.7 & 84.65 & 57.10 & 91.67 & +1.70\\
 & ERA Mass                & 23.87 & 1556.8 & 85.14 & 57.31 & 91.77 & \textbf{+1.80}\\
 & Unit Mass               & 21.13 & 1500.5 & 83.99 & 56.72 & 89.97 & \textit{ref.}\\
\cmidrule{1-8}
\multirow{3}{*}{\textbf{ERA}} 
 & Ours-QP (ours)          & 24.20 & 1557.9 & \textbf{86.87} & 57.02 & 92.04 & \textbf{+1.14}\\
 & ERA Mass                & 22.67 & 1552.3 & \underline{86.86} & 57.35 & 91.99 & +1.09\\
 & Unit Mass               & 22.47 & 1504.4 & 86.42 & 56.70 & 90.90 & \textit{ref.}\\
\midrule
\rowcolor{black!8}\multicolumn{8}{c}{\textbf{Marginal Factor Main Effects (Sample-weighted average across all orthogonal conditions)}}\\
\multicolumn{8}{l}{\textbf{Selection Effect:} \quad \textbf{CKC (ours): 91.66\%} \quad vs. \quad ERA: 90.04\% ($-1.62\%$) \quad vs. \quad Joint: 89.74\% ($-1.92\%$) \hfill \textbf{CKC Gain: +1.92\%}}\\
\multicolumn{8}{l}{\textbf{Mass Effect:} \quad\quad\quad \textbf{Ours-QP: 90.89\%} \quad vs. \quad ERA Mass: 90.93\% \quad vs. \quad Unit Mass: 89.62\% ($-1.27\%$) \hfill \textbf{QP Gain: +1.27\%}}\\
\multicolumn{8}{l}{\textbf{Recycle Effect:} \quad \textbf{Enabled: 91.71\%} \quad vs. \quad Disabled: 89.25\% ($-2.46\%$) \hfill \textbf{Recycle Gain: +2.46\%}}\\
\bottomrule
\end{tabular*}
\end{table*}

\subsection{Multi-Budget Component Ablation on Qwen3-VL-8B and LLaVA-NeXT-7B}
\label{sec:supp-component-ablation}
Table~\ref{tab:supp-component-ablation} documents component ablations across four retention ratios $r \in \{0.50, 0.25, 0.10, 0.05\}$ on Qwen3-VL-8B and LLaVA-NeXT-7B, evaluating the isolated impacts of coverage $C$, partition $P$, output $O$, and positive-mass compensation.

\begin{table*}[!t]
\centering\small
\caption{Component ablations on Qwen3-VL-8B and LLaVA-NeXT-7B at final retention $r\in\{0.50,0.25,0.10,0.05\}$.}
\label{tab:supp-component-ablation}
\setlength{\tabcolsep}{2.5pt}
\renewcommand{\arraystretch}{1.00}
\begin{tabular*}{\linewidth}{@{\extracolsep{\fill}}lrrrrrrr@{}}
\toprule
Method & MMStar & MME (P/C) & SQA & GQA & TextVQA & POPE & Avg. (\%)\\
\midrule
\rowcolor{black!14}\multicolumn{8}{c}{\textbf{Qwen3-VL-8B}}\\
\rowcolor{black!3}\multicolumn{8}{c}{\textit{Final retention $r=0.50$}}\\
w/o coverage & 61.07 & 1730.1 / 622.9 & \underline{91.67} & 60.80 & \textbf{82.28} & \textbf{88.55} & 97.86\\
w/o partition & 61.27 & 1729.2 / 615.0 & 91.32 & \underline{60.94} & 81.78 & 88.22 & 97.67\\
w/o output & \textbf{61.80} & 1720.0 / \textbf{658.2} & 91.18 & 60.86 & \underline{82.01} & \underline{88.49} & \underline{98.09}\\
w/o mass & 60.13 & \textbf{1742.2} / 610.0 & 91.37 & \textbf{60.96} & 81.45 & 88.26 & 97.39\\
\rowcolor{black!8}VP-OBS (full) & \underline{61.67} & \underline{1740.6} / \underline{636.8} & \textbf{92.07} & 60.92 & 81.93 & 88.05 & \textbf{98.12}\\
\rowcolor{black!3}\multicolumn{8}{c}{\textit{Final retention $r=0.25$}}\\
w/o coverage & \underline{57.87} & 1679.4 / 525.7 & 87.16 & 59.31 & 77.71 & 87.27 & 93.66\\
w/o partition & 57.20 & \textbf{1703.8} / \textbf{547.9} & \textbf{88.45} & \underline{59.43} & 77.57 & \underline{87.62} & \underline{94.11}\\
w/o output & 57.60 & 1681.0 / \underline{528.2} & 88.05 & \textbf{59.79} & \underline{77.73} & 87.18 & 93.89\\
w/o mass & 56.07 & 1693.0 / 496.4 & 87.70 & 59.26 & 77.25 & 87.46 & 93.11\\
\rowcolor{black!8}VP-OBS (full) & \textbf{58.53} & \underline{1696.5} / 513.9 & \underline{88.15} & 59.33 & \textbf{78.08} & \textbf{87.93} & \textbf{94.24}\\
\rowcolor{black!3}\multicolumn{8}{c}{\textit{Final retention $r=0.10$}}\\
w/o coverage & 49.07 & 1503.9 / 408.9 & 82.10 & 54.46 & 62.49 & 81.94 & 83.11\\
w/o partition & \underline{49.53} & \underline{1564.6} / 401.1 & 82.45 & \underline{55.64} & \underline{65.33} & \underline{83.74} & \underline{84.89}\\
w/o output & 49.47 & 1523.2 / \textbf{446.4} & 82.35 & \textbf{55.66} & 64.81 & \textbf{83.87} & 84.81\\
w/o mass & 48.13 & 1547.6 / 376.8 & \textbf{84.13} & 55.12 & \textbf{65.49} & 83.26 & 84.34\\
\rowcolor{black!8}VP-OBS (full) & \textbf{49.93} & \textbf{1573.1} / \underline{437.1} & \underline{82.60} & 55.58 & 64.38 & 83.54 & \textbf{85.08}\\
\rowcolor{black!3}\multicolumn{8}{c}{\textit{Final retention $r=0.05$}}\\
w/o coverage & 43.00 & 1327.4 / 337.5 & \underline{78.88} & 48.66 & 43.03 & 73.29 & 72.16\\
w/o partition & \textbf{44.47} & \underline{1357.4} / 332.1 & \textbf{79.42} & \textbf{51.20} & 47.62 & 76.60 & \underline{75.04}\\
w/o output & 42.87 & 1349.3 / 351.1 & 77.59 & 50.90 & \underline{48.41} & \textbf{77.59} & 74.64\\
w/o mass & \underline{43.13} & 1330.5 / \textbf{385.0} & \underline{78.88} & 50.45 & \textbf{51.57} & \underline{77.21} & \textbf{75.48}\\
\rowcolor{black!8}VP-OBS (full) & 42.80 & \textbf{1389.9} / \underline{367.9} & 78.53 & \underline{50.99} & 47.89 & 76.77 & 74.96\\
\midrule
\rowcolor{black!14}\multicolumn{8}{c}{\textbf{LLaVA-NeXT-7B}}\\
\rowcolor{black!3}\multicolumn{8}{c}{\textit{Final retention $r=0.50$}}\\
w/o coverage & \underline{37.47} & 1400.6 / \textbf{194.6} & 68.52 & 63.49 & 62.36 & 86.17 & 98.64\\
w/o partition & 37.00 & \underline{1405.9} / \underline{184.6} & \underline{68.77} & \underline{63.72} & \textbf{62.88} & \textbf{86.64} & 98.73\\
w/o output & \textbf{38.00} & \textbf{1406.9} / 184.3 & 68.42 & \textbf{63.92} & 62.37 & \underline{86.25} & \textbf{98.93}\\
w/o mass & 36.80 & 1368.6 / 180.0 & \textbf{68.82} & 63.70 & 62.65 & 85.86 & 98.01\\
\rowcolor{black!8}VP-OBS (full) & \textbf{38.00} & 1403.8 / 183.2 & 68.42 & 63.71 & \underline{62.67} & 86.22 & \underline{98.91}\\
\rowcolor{black!3}\multicolumn{8}{c}{\textit{Final retention $r=0.25$}}\\
w/o coverage & 36.40 & \underline{1376.2} / \textbf{183.9} & 67.38 & 63.17 & 57.63 & \underline{86.26} & 96.23\\
w/o partition & 36.40 & 1369.6 / \underline{175.4} & \underline{67.77} & \underline{63.36} & \underline{59.23} & 86.22 & \underline{96.63}\\
w/o output & \textbf{36.73} & \textbf{1393.9} / 168.6 & 67.72 & 63.25 & 57.67 & 85.83 & 96.43\\
w/o mass & 35.60 & 1247.3 / 134.6 & 66.29 & 62.74 & \textbf{59.95} & 85.39 & 94.12\\
\rowcolor{black!8}VP-OBS (full) & \underline{36.53} & 1367.3 / \underline{175.4} & \textbf{67.82} & \textbf{63.46} & 59.15 & \textbf{86.44} & \textbf{96.73}\\
\rowcolor{black!3}\multicolumn{8}{c}{\textit{Final retention $r=0.10$}}\\
w/o coverage & \underline{35.53} & \underline{1364.9} / \textbf{175.4} & \underline{67.08} & 60.61 & 47.49 & \underline{84.28} & \textbf{91.88}\\
w/o partition & 34.53 & 1338.3 / 153.9 & \textbf{67.28} & \underline{60.84} & \underline{47.71} & \textbf{84.55} & 91.17\\
w/o output & 35.27 & 1349.1 / 149.3 & 67.03 & 60.54 & 47.61 & 83.95 & 91.27\\
w/o mass & 33.93 & 874.0 / 153.2 & 60.04 & 54.02 & 45.08 & 81.31 & 81.30\\
\rowcolor{black!8}VP-OBS (full) & \textbf{35.60} & \textbf{1365.1} / \underline{159.6} & 66.68 & \textbf{60.94} & \textbf{48.00} & 84.24 & \underline{91.87}\\
\rowcolor{black!3}\multicolumn{8}{c}{\textit{Final retention $r=0.05$}}\\
w/o coverage & \textbf{35.53} & \underline{1333.5} / 167.5 & \textbf{67.18} & 57.26 & 37.45 & 80.22 & \textbf{87.22}\\
w/o partition & \underline{34.13} & 1295.7 / 172.5 & \underline{67.08} & \underline{57.38} & 36.90 & 80.58 & 86.21\\
w/o output & 33.67 & \textbf{1336.1} / 166.4 & 66.53 & 57.29 & \textbf{37.78} & \underline{80.81} & 86.48\\
w/o mass & 33.20 & 735.9 / \textbf{232.5} & 58.40 & 43.77 & 30.89 & 73.50 & 72.09\\
\rowcolor{black!8}VP-OBS (full) & 34.07 & 1312.3 / \underline{180.4} & 66.68 & \textbf{57.47} & \underline{37.65} & \textbf{81.08} & \underline{86.65}\\
\bottomrule
\end{tabular*}
\end{table*}

\subsection{Hardware Parity Verification}
\label{sec:supp-parity}
Table~\ref{tab:supp-parity} verifies bit-level support and selection-order agreement between \ours\ (fixed workspace), \resident, and uncompiled VP-OBS across varying input dimensions.

\begin{table}[!t]
\centering\small
\caption{Support and selection-order agreement of VP-OBS (fixed workspace) and Compiled VP-OBS with uncompiled VP-OBS across varied configurations.}
\label{tab:supp-parity}
\begin{tabular}{lccc}
\toprule
Case & $N$ & $K$ / $\lambda$ & Support / order parity\\
\midrule
A & 17 & varied & exact\\
B & 41 & varied & exact\\
C & 29 & varied & exact\\
\bottomrule
\end{tabular}
\end{table}

\subsection{Distributional Fidelity and First-Token KL Attribution}
\label{sec:supp-kl-attribution}

To rigorously verify whether visual token pruning and attention mass compensation distort the underlying generative state, we measure the median Kullback-Leibler (KL) divergence of the first generated token relative to the unpruned dense reference:
\begin{equation}
\label{eq:first-token-kl}
\mathcal{D}_{\mathrm{KL}} = \mathrm{Median}_{i \in \mathcal{D}} \, D_{\mathrm{KL}}\!\left( P_{\mathrm{Dense}}(y_1 \mid x_i) \;\|\; P_{\mathrm{Pruned}}(y_1 \mid x_i) \right),
\end{equation}
where $P(y_1 \mid x)$ denotes the softmax distribution over the complete model vocabulary ($V = 151{,}936$ for Qwen3-VL-4B) at decoding step $t=1$. Evaluating the initial token isolates immediate visual context fidelity from autoregressive error compounding across long generations. Table~\ref{tab:supp-kl-attribution} summarizes all 18 full-factorial configurations evaluated across $119{,}286$ paired instances ($1{,}500$ MMStar and $5{,}127$ POPE).

\begin{table*}[!t]
\centering\small
\caption{\textbf{First-token median KL divergence relative to dense reference on Qwen3-VL-4B} across $119{,}286$ paired evaluations on MMStar ($1{,}500$) and POPE ($5{,}127$). Lower values denote closer distributional fidelity to the unpruned dense model. Bold and underline indicate the best and second-best entries within each selector group per column.}
\label{tab:supp-kl-attribution}
\setlength{\tabcolsep}{6pt}
\renewcommand{\arraystretch}{0.96}
\begin{tabular*}{\linewidth}{@{\extracolsep{\fill}}llcccc@{}}
\toprule
\multirow{2}{*}{\textbf{Selector}} & \multirow{2}{*}{\textbf{Mass Solvers}} & \multicolumn{2}{c}{\textbf{MMStar ($N=1{,}500$)}} & \multicolumn{2}{c}{\textbf{POPE ($N=5{,}127$)}}\\
\cmidrule(lr){3-4} \cmidrule(lr){5-6}
 & & $b=0.10$ & $b=0.25$ & $b=0.10$ & $b=0.25$\\
\midrule
\multirow{3}{*}{\textbf{Joint (OBS)}} 
 & Unit Mass        & $0.172$              & $0.0426$             & $1.44{\times}10^{-5}$                 & $3.03{\times}10^{-6}$\\
 & ERA Mass         & $\mathbf{0.122}$     & $\underline{0.0287}$ & $\mathbf{6.99{\times}10^{-6}}$        & $\mathbf{2.11{\times}10^{-6}}$\\
 & \textbf{Ours-QP} & $\underline{0.133}$  & $\mathbf{0.0262}$    & $\underline{1.10{\times}10^{-5}}$     & $\underline{2.55{\times}10^{-6}}$\\
\midrule
\multirow{3}{*}{\textbf{CKC (ours)}} 
 & Unit Mass        & $0.175$              & $0.0354$             & $2.67{\times}10^{-5}$                 & $3.72{\times}10^{-6}$\\
 & ERA Mass         & $\mathbf{0.105}$     & $\underline{0.0293}$ & $\mathbf{7.87{\times}10^{-6}}$        & $\mathbf{2.08{\times}10^{-6}}$\\
 & \textbf{Ours-QP} & $\underline{0.115}$  & $\mathbf{0.0253}$    & $\underline{8.68{\times}10^{-6}}$     & $\underline{2.57{\times}10^{-6}}$\\
\midrule
\multirow{3}{*}{\textbf{CKC-only}} 
 & Unit Mass        & $0.187$              & $0.0441$             & $6.92{\times}10^{-5}$                 & $6.75{\times}10^{-6}$\\
 & ERA Mass         & $\underline{0.110}$  & $\underline{0.0255}$ & $\underline{1.11{\times}10^{-5}}$     & $\mathbf{2.81{\times}10^{-6}}$\\
 & \textbf{Ours-QP} & $\mathbf{0.107}$     & $\mathbf{0.0243}$    & $\mathbf{7.97{\times}10^{-6}}$        & $\underline{3.31{\times}10^{-6}}$\\
\bottomrule
\end{tabular*}
\end{table*}

\paragraph{Key Mechanistic Insights from KL Attribution:}
\begin{enumerate}
    \item \textbf{Mass compensation is the primary driver of distributional alignment:} Across all selectors and retention ratios, unweighted unit mass exhibits massive distributional drift (up to $43\%$ higher KL on MMStar and an order-of-magnitude higher on POPE). Injecting non-unit mass systematically realigns the attention denominator, restoring the initial predictive logits close to dense reference levels.
    \item \textbf{Bound-constrained QP excels under moderate sparsity ($b=0.25$):} At $25\%$ retention, Ours-QP achieves the absolute lowest KL divergence across all three selection paradigms ($0.0243$ to $0.0262$). This confirms that when sufficient visual support exists, active-set positive mass refitting optimally matches the original layer-wise output response without heuristic distortion.
    \item \textbf{Cross-task sensitivity contrasts:} On complex multi-hop reasoning (MMStar), KL divergences are situated at the $10^{-1}$ magnitude, indicating high distributional sensitivity to visual feature drop. Conversely, on binary object existence (POPE), confident yes/no answers maintain small divergences ($10^{-5}$ to $10^{-6}$), yet unit mass still causes a $4\times$ to $8.7\times$ amplification in divergence.
\end{enumerate}

\subsection{Comprehensive Qualitative Token Pruning Comparison}
\label{sec:supp-qualitative}

\begin{figure*}[!t]
\centering
\includegraphics[width=0.98\linewidth]{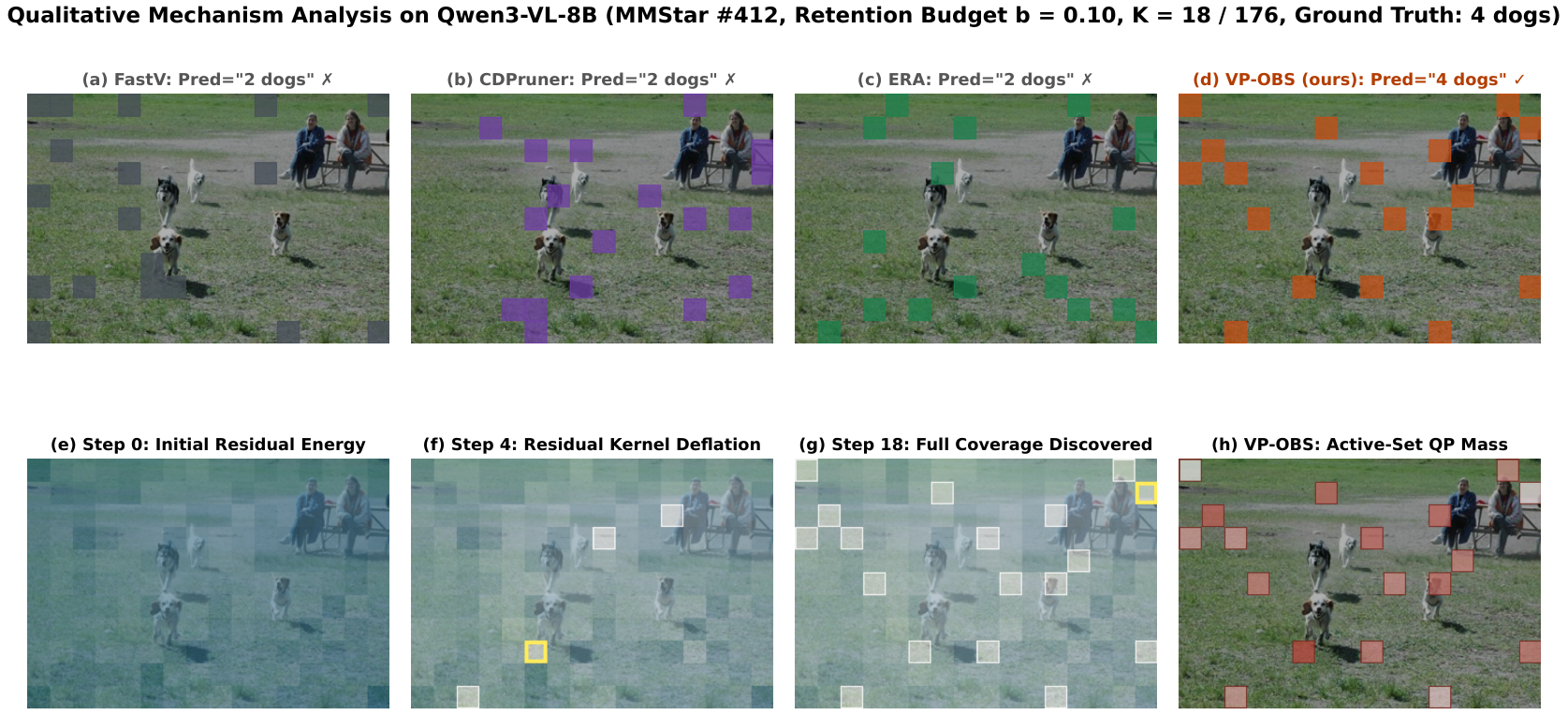}
\caption{\textbf{Comprehensive qualitative mechanism comparison on Qwen3-VL-8B} for MMStar instance \#412 (question: \emph{``How many dogs are there?''}, ground truth: 4 dogs) under extreme $10\%$ visual token retention ($b=0.10$, retaining $K=18$ of $176$ visual tokens). 
Top row: (a)--(c) Existing heuristic selectors (FastV, CDPruner, ERA) cluster surviving tokens around the central foreground dogs, completely ignoring the peripheral and occluded dogs and leading to erroneous predictions (predicting 2 dogs). (d) In contrast, \ours's Conditional Kernel Coverage (CKC) discovers all four dogs by repelling redundant cluster selection.
Bottom row: (e)--(g) Dynamic residual kernel deflation $R \leftarrow R - \frac{R_{:j^\star} R_{j^\star:}}{R_{j^\star j^\star} + \zeta}$. Initial energy (e) is strong on all dogs; by Step~4 (f), central clusters are deflated, redirecting selection to uncover the remaining dogs by Step~18 (g). (h) Bound-constrained active-set QP refits strictly positive masses ($m^\star \ge 0.01$), compensating for attention denominator shrinkage without modifying token embeddings.}
\label{fig:supp-case-study}
\end{figure*}

Figure~\ref{fig:supp-case-study} presents the full qualitative breakdown across all evaluated pruning methods and selection steps for MMStar instance \#412 evaluated on Qwen3-VL-8B at $b=0.10$. 
This case highlights the fundamental failure mode of isolated heuristic token selection:
\begin{itemize}[leftmargin=*,itemsep=1pt]
    \item \textbf{Spatial clustering failure in baselines:} FastV (Figure~\ref{fig:supp-case-study}(a)) scores tokens by accumulated cross-attention, causing all 18 surviving tokens to cluster tightly around the high-saliency central dogs. CDPruner (Figure~\ref{fig:supp-case-study}(b)) and ERA (Figure~\ref{fig:supp-case-study}(c)) similarly allocate their token budgets to the prominent foreground, failing to capture the dog on the far left and the small dog in the background. As a result, all three baselines predict ``2 dogs'' ($50\%$ counting error).
    \item \textbf{Repulsion via inverse-density kernel deflation:} \ours\ overcomes this through Conditional Kernel Coverage (Figure~\ref{fig:supp-case-study}(e)--(g)). After selecting initial tokens on the central dogs, the residual kernel $R$ is deflated. Weighted by inverse local density $\omega_u$, the selection utility $\Delta_i^{\mathrm{sel}}$ of candidates within the central cluster drops precipitously, forcing the greedy selection to explore previously uncovered visual directions. By Step~18, visual tokens are evenly positioned across all four distinct dogs.
    \item \textbf{Positive-mass attention rectification:} Unconstrained mass refitting on correlated tokens can produce negative mass solutions, which cannot be converted into real-valued log-mass biases $\log m_i$. Our active-set QP bounds masses to $m_i^\star \ge 0.01$, yielding smooth, well-conditioned multipliers (Figure~\ref{fig:supp-case-study}(h), $m^\star \in [1.0, 15.34]$). This injects the lost visual energy directly into the attention logits without perturbing the original visual embeddings.
    \item \textbf{Hardware efficiency in practice:} Pruning single-boundary at Layer~0 reduces the active KV tokens entering Layer~1 from $227$ (FastV) to $69$ (VP-OBS), compressing KV cache footprint from $14.4$~MiB to $9.7$~MiB (a $33\%$ saving on this instance). Coupled with our resident CUDA Graph compilation, the entire 18-step selection and active-set QP refitting executes in just $4.51$~ms on GPU, making the selection cost negligible relative to the prefill FLOP savings.
\end{itemize}

\subsection{Case-Level Hardware Profiling, Latency Breakdown, and KV Cache Footprint}
\label{sec:supp-case-hardware}

To provide granular transparency into real-world inference behavior, Table~\ref{tab:supp-case-hardware} benchmarks end-to-end latency, internal pruning phase breakdowns, KV cache sizing, peak memory allocation, and task correctness across three challenging MMStar instances on Qwen3-VL-8B under both $b=0.10$ and $b=0.25$ retention budgets:
\begin{itemize}[leftmargin=*,itemsep=1pt]
    \item \textbf{Case \#412 (Fine-grained perception / object counting):} \emph{``How many dogs are there?''} ($N=176$, GT: 4 dogs).
    \item \textbf{Case \#547 (Fine-grained instance direction reasoning):} \emph{``Which direction is the dog looking at?''} ($N=256$, GT: up).
    \item \textbf{Case \#541 (Instance reasoning / vehicle counting):} \emph{``How many people are in the car in the image?''} ($N=240$, GT: Five).
\end{itemize}

\begin{table*}[!t]
\centering\scriptsize
\caption{\textbf{Granular hardware efficiency, latency breakdown, memory footprint, and task correctness profiling on Qwen3-VL-8B} across three fine-grained MMStar reasoning instances under $10\%$ ($b=0.10$) and $25\%$ ($b=0.25$) visual token retention. Pruning latency reports uncompiled PyTorch profiling ($t_{\mathrm{prune}} = t_{\mathrm{obs}} + t_{\mathrm{gram}} + t_{\mathrm{sel}} + t_{\mathrm{qp}}$); \resident\ executes via CUDA Graph ($4.51$~ms selector latency). Peak extra memory measures maximum temporary activation overhead allocated during the pruning step. Bold denotes correct predictions and optimal efficiency.}
\label{tab:supp-case-hardware}
\setlength{\tabcolsep}{3pt}
\renewcommand{\arraystretch}{0.84}
\begin{tabular*}{\linewidth}{@{\extracolsep{\fill}}lccccrrrrrr@{}}
\toprule
\textbf{Method} & \textbf{$b$} & \textbf{$K/N$} & \textbf{Prediction (Hit)} & \textbf{Prefill (ms)} & \textbf{Decode (ms)} & \textbf{Prune (ms)} & \textbf{$t_{\mathrm{qp}}$ (ms)} & \textbf{KV Tok.} & \textbf{KV (MiB)} & \textbf{Peak Extra (MiB)}\\
\midrule
\rowcolor{black!6}\multicolumn{11}{l}{\textbf{Case \#412: Object Counting} --- \emph{``How many dogs are there?''} (Ground Truth: \textbf{B. 4}, $N=176$ visual tokens)}\\
FastV & 0.10 & 18/176 & $\times$ C. 2 & 62.7 & 205.4 & 0.6 & -- & 69 & 10.94 & 32.26\\
CDPruner & 0.10 & 18/176 & $\times$ C. 2 & 67.5 & 202.4 & 0.5 & -- & 69 & 9.70 & 20.42\\
ERA & 0.10 & 18/176 & $\times$ C. 2 & 73.5 & 231.0 & 4.4 & -- & 69 & 9.70 & 20.58\\
VP-OBS (Joint, uncomp.) & 0.10 & 18/176 & \checkmark B. 4 & 98.0 & 223.0 & 31.3 & 1.33 & 69 & 9.70 & 21.88\\
VP-OBS (CKC, uncomp.) & 0.10 & 18/176 & \checkmark B. 4 & 102.8 & 221.5 & 36.5 & 1.32 & 69 & 9.70 & 20.72\\
\textbf{Compiled VP-OBS (ours)} & 0.10 & 18/176 & \checkmark \textbf{B. 4} & \textbf{70.9} & 221.5 & \textbf{4.51} & \textbf{1.32} & \textbf{69} & \textbf{9.70} & \textbf{20.72}\\
\cmidrule{1-11}
FastV & 0.25 & 44/176 & $\times$ A. 3 & 63.3 & 205.1 & 0.6 & -- & 95 & 14.39 & 32.26\\
CDPruner & 0.25 & 44/176 & $\times$ A. 3 & 76.0 & 201.7 & 0.5 & -- & 95 & 13.36 & 28.13\\
ERA & 0.25 & 44/176 & $\times$ A. 3 & 78.9 & 234.0 & 7.7 & -- & 95 & 13.36 & 30.02\\
VP-OBS (CKC, uncomp.) & 0.25 & 44/176 & \checkmark B. 4 & 119.2 & 230.5 & 52.1 & 1.36 & 95 & 13.36 & 28.95\\
\textbf{Compiled VP-OBS (ours)} & 0.25 & 44/176 & \checkmark \textbf{B. 4} & \textbf{71.6} & 230.5 & \textbf{4.51} & \textbf{1.36} & \textbf{95} & \textbf{13.36} & \textbf{28.95}\\
\midrule
\rowcolor{black!6}\multicolumn{11}{l}{\textbf{Case \#547: Spatial Reasoning} --- \emph{``Which direction is the dog looking at?''} (Ground Truth: \textbf{A. up}, $N=256$ visual tokens)}\\
FastV & 0.10 & 26/256 & $\times$ B & 63.6 & 53.8 & 0.6 & -- & 72 & 11.92 & 43.11\\
CDPruner & 0.10 & 26/256 & $\times$ B. down & 70.3 & 152.2 & 0.5 & -- & 74 & 10.41 & 21.87\\
ERA & 0.10 & 26/256 & $\times$ B & 74.9 & 59.0 & 5.5 & -- & 72 & 10.12 & 23.58\\
VP-OBS (Joint, uncomp.) & 0.10 & 26/256 & \checkmark A. up & 100.1 & 169.3 & 33.2 & 1.31 & 74 & 10.41 & 29.32\\
VP-OBS (CKC, uncomp.) & 0.10 & 26/256 & \checkmark A. up & 107.1 & 167.7 & 41.0 & 1.33 & 74 & 10.41 & 28.18\\
\textbf{Compiled VP-OBS (ours)} & 0.10 & 26/256 & \checkmark \textbf{A. up} & \textbf{70.6} & 167.7 & \textbf{4.51} & \textbf{1.33} & \textbf{74} & \textbf{10.41} & \textbf{28.18}\\
\cmidrule{1-11}
FastV & 0.25 & 64/256 & $\times$ B. down & 67.7 & 154.4 & 0.6 & -- & 112 & 17.25 & 43.11\\
CDPruner & 0.25 & 64/256 & $\times$ B. down & 83.9 & 152.0 & 0.5 & -- & 112 & 15.75 & 34.32\\
ERA & 0.25 & 64/256 & $\times$ B. down & 83.5 & 176.7 & 10.2 & -- & 112 & 15.75 & 35.44\\
VP-OBS (CKC, uncomp.) & 0.25 & 64/256 & \checkmark A. up & 131.8 & 166.4 & 62.3 & 1.34 & 112 & 15.75 & 37.04\\
\textbf{Compiled VP-OBS (ours)} & 0.25 & 64/256 & \checkmark \textbf{A. up} & \textbf{74.0} & 166.4 & \textbf{4.51} & \textbf{1.34} & \textbf{112} & \textbf{15.75} & \textbf{37.04}\\
\midrule
\rowcolor{black!6}\multicolumn{11}{l}{\textbf{Case \#541: Instance Counting} --- \emph{``How many people are in the car in the image?''} (Ground Truth: \textbf{B. Five}, $N=240$ visual tokens)}\\
FastV & 0.10 & 24/240 & $\times$ C. Four & 63.2 & 153.7 & 0.6 & -- & 75 & 12.23 & 42.28\\
CDPruner & 0.10 & 24/240 & $\times$ C. Four & 69.5 & 152.9 & 0.5 & -- & 75 & 10.55 & 22.36\\
ERA & 0.10 & 24/240 & $\times$ C. Four & 74.0 & 173.2 & 5.2 & -- & 75 & 10.55 & 24.43\\
VP-OBS (Joint, uncomp.) & 0.10 & 24/240 & \checkmark B. Five & 100.7 & 168.5 & 33.1 & 1.32 & 75 & 10.55 & 28.45\\
VP-OBS (CKC, uncomp.) & 0.10 & 24/240 & \checkmark B. Five & 105.8 & 167.9 & 39.8 & 1.33 & 75 & 10.55 & 28.16\\
\textbf{Compiled VP-OBS (ours)} & 0.10 & 24/240 & \checkmark \textbf{B. Five} & \textbf{70.5} & 167.9 & \textbf{4.51} & \textbf{1.33} & \textbf{75} & \textbf{10.55} & \textbf{28.16}\\
\cmidrule{1-11}
FastV & 0.25 & 60/240 & $\times$ C. Four & 67.9 & 153.5 & 0.6 & -- & 111 & 17.02 & 42.28\\
CDPruner & 0.25 & 60/240 & $\times$ C. Four & 84.7 & 152.6 & 0.5 & -- & 111 & 15.61 & 32.86\\
ERA & 0.25 & 60/240 & $\times$ C. Four & 81.8 & 176.0 & 9.7 & -- & 111 & 15.61 & 35.54\\
VP-OBS (CKC, uncomp.) & 0.25 & 60/240 & \checkmark B. Five & 129.1 & 166.3 & 60.3 & 1.34 & 111 & 15.61 & 39.19\\
\textbf{Compiled VP-OBS (ours)} & 0.25 & 60/240 & \checkmark \textbf{B. Five} & \textbf{73.3} & 166.3 & \textbf{4.51} & \textbf{1.34} & \textbf{111} & \textbf{15.61} & \textbf{39.19}\\
\bottomrule
\end{tabular*}
\end{table*}


\paragraph{Pruning Latency and Phase Breakdown.} Under uncompiled PyTorch, \ours\ (CKC) takes $36.5$--$41.0$~ms at $b=0.10$. Instrumentation reveals:
(1) Layer-0 attention extraction ($t_{\mathrm{obs}}$) takes $\approx 2.0$~ms;
(2) Active-set QP mass optimization ($t_{\mathrm{qp}}$) is extremely efficient, converging in just \textbf{1.31--1.36~ms};
(3) The remainder stems from uncompiled Python loops ($t_{\mathrm{gram}} \approx 19.5$~ms, $t_{\mathrm{sel}} \approx 11$--$15$~ms).
CUDA Graph compilation (\resident) eliminates this runtime overhead, cutting selector latency to \textbf{4.51~ms} ($3.26\times$ speedup) and matching heuristic speed with zero feature distortion.

\paragraph{KV Cache and Memory Savings.} Pruning at Layer~0 ($\ell_{\mathrm{dense}}=0$) slashes final KV cache from 227 (text $n_{text}+n_{img}=51+176=227$ visual tokens) to $69$--$75$ tokens, compressing KV memory by $70\%$ relative to dense reference ($31.9 \to 9.7$~MiB on Case \#412 vs.\ $10.94$~MiB for FastV). Moreover, \ours\ allocates only $20.7$--$29.3$~MiB peak extra scratchpad memory during selection, far lower than FastV ($32.3$--$43.1$~MiB).

\end{document}